%% file: main.tex
\documentclass[10pt,twocolumn,letterpaper]{article}

\usepackage[pagenumbers]{cvpr} %

\input{preamble}
\newcommand{\arxivversion}{}  %

\definecolor{cvprblue}{rgb}{0.21,0.49,0.74}
\definecolor{halomagenta}{RGB}{204,24,140}
\usepackage[pagebackref,breaklinks,colorlinks,allcolors=cvprblue]{hyperref}
\hypersetup{pdftitle={Not All Tokens Are Worth Seeing: The Role of Background Tokens in Object-Centric Video Reasoning},pdfauthor={Saman Motamed, Minghao Chen, Luc Van Gool, Iro Laina}}

\def\confName{arXiv}
\def\confYear{2026}

\title{Not All Tokens Are Worth Seeing: The Role of Background Tokens in Object-Centric Video Reasoning}

\author{Saman Motamed$^{1,2}$ \quad Minghao Chen$^{2}$ \quad Luc Van Gool$^{1}$ \quad Iro Laina$^{2}$\\[3pt]
  {\small $^1$INSAIT, Sofia University ``St. Kliment Ohridski'' \quad $^2$Visual Geometry Group, University of Oxford}\\[5pt]
  {\small\textcolor{black}{\emph{Project Page:}}\hspace{0.8em}{\tt\href{https://halotok.insait.ai}{\textcolor{halomagenta}{https://halotok.insait.ai}}}}}

\begin{document}
\twocolumn[{%
  \renewcommand\twocolumn[1][]{#1}%
  \maketitle
  \begin{center}
    \includegraphics[width=\textwidth]{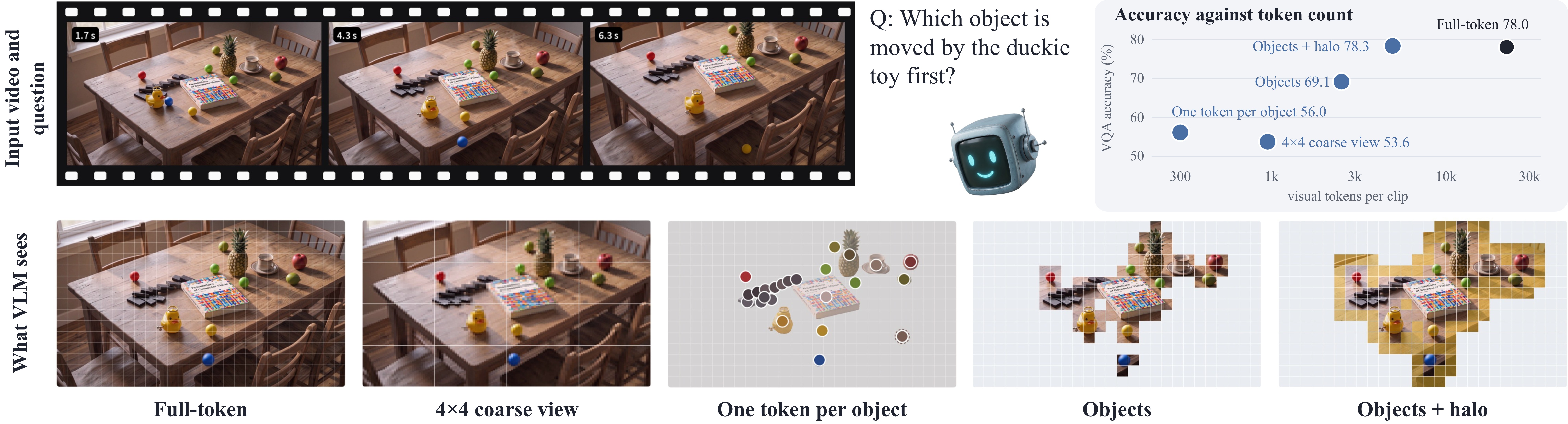}
    \captionof{figure}{\textbf{Are the objects enough?}
    A person can tell which object the duckie toy moves first by watching the objects alone. A VLM trained only on the object tokens cannot keep up with the same model trained on every token.
    We investigate why, and trace the missing information to the background. The vision encoder places part of what it knows about each object in the tokens right next to it, so background tokens are not all equal.
    Keeping that halo of tokens along with the objects closes the gap with far fewer tokens.
    Top right: accuracy against visual tokens. Bottom: what the VLM sees under each input.}
    \label{fig:teaser}
  \end{center}
  \vspace{0.6em}
}]

\input{sec_arxiv/0_abstract}
\input{sec_arxiv/1_intro}
\input{sec_arxiv/2_related}
\input{sec_arxiv/3_tasks}
\input{sec_arxiv/4_reduction}
\input{sec_arxiv/5_objects}
\input{sec_arxiv/6_analysis}
\input{sec_arxiv/7_experiments}
\input{sec_arxiv/8_conclusion}
{
    \small
    \bibliographystyle{ieeenat_fullname}
    \bibliography{main}
}

\input{sec_arxiv/X_suppl_v2}

\end{document}

%% file: preamble.tex
\makeatletter
\renewcommand\paragraph{\@startsection{paragraph}{4}{\z@}{1.2ex \@plus .2ex \@minus .2ex}{-1em}{\normalfont\normalsize\bfseries}}
\makeatother

\usepackage{graphicx}
\usepackage{adjustbox}
\usepackage{capt-of}   %
\usepackage{booktabs}
\usepackage{array}
\usepackage{multirow}
\usepackage{amsmath,amssymb}
\usepackage{xspace}
\usepackage{xcolor}
\usepackage{colortbl}
\usepackage{arydshln}   %
\definecolor{bestbg}{RGB}{214,236,216}
\definecolor{secondbg}{RGB}{250,228,204}

\definecolor{oursbg}{RGB}{232,240,250}   %
\definecolor{trainedfg}{RGB}{31,92,168}   %
\definecolor{freefg}{RGB}{176,38,128}    %

\usepackage{enumitem}
\usepackage{pifont}
\usepackage[most]{tcolorbox}   %
\definecolor{promptacc}{RGB}{47,92,150}   %
\definecolor{sysacc}{RGB}{95,95,95}       %
\newtcolorbox{promptbox}[2][promptacc]{breakable, enhanced, colback=#1!4!white, colframe=#1!45!white, boxrule=0.5pt, arc=3pt,
  borderline west={2.2pt}{0pt}{#1!80!white}, left=8pt, right=6pt, top=5pt, bottom=5pt, fontupper=\footnotesize\color{black!88},
  fonttitle=\small\bfseries\sffamily, coltitle=#1!85!black, colbacktitle=#1!10!white, titlerule=0pt, toptitle=2.5pt, bottomtitle=2.5pt,
  before skip=6pt, after skip=9pt, title={#2}}   %

\newcommand{\qwen}{Qwen3-VL\xspace}          %
\newcommand{\internvl}{InternVL\xspace}

\newcommand{\taskP}{\textsc{Plausibility}\xspace}
\newcommand{\taskC}{\textsc{Cause and Count}\xspace}
\newcommand{\taskPs}{\textsc{Plaus.}\xspace}   %
\newcommand{\taskCs}{\textsc{C\&C}\xspace}

\newcommand{\Thumb}[1]{low-resolution frames\xspace}  %

\newcommand{\Halo}{HaloTok\xspace}  %

\newcommand{\ThumbC}[1]{Low-resolution frames\xspace}

\AtEndPreamble{\crefname{suppsection}{Suppl.~Sec.}{Suppl.~Secs.}\Crefname{suppsection}{Suppl.~Sec.}{Suppl.~Secs.}%
  \crefname{supptable}{Suppl.~Tab.}{Suppl.~Tabs.}\Crefname{supptable}{Suppl.~Table}{Suppl.~Tables}%
  \crefname{suppfigure}{Suppl.~Fig.}{Suppl.~Figs.}\Crefname{suppfigure}{Suppl.~Figure}{Suppl.~Figures}}

\usepackage{etoolbox}
\AtBeginEnvironment{table}{\setlength{\abovecaptionskip}{2pt}\setlength{\belowcaptionskip}{6pt}}
\AtBeginEnvironment{table*}{\setlength{\abovecaptionskip}{2pt}\setlength{\belowcaptionskip}{6pt}}

%% file: sec_arxiv/0_abstract.tex
\begin{abstract}
Many visual question answering (VQA) tasks on video depend on how specific objects move, change and interact, such as \emph{which} one moved, \emph{what} hit it, \emph{how many} landed in a basket, or \emph{whether} what happened was physically plausible. A person could answer such questions from a clip that shows only the objects, with everything else blanked out. \emph{Is that enough for a video language model (VLM), and if not, what else does it need to see?} To address this question, we analyze object-centric reasoning in VLMs, tracing which visual tokens carry information about individual objects. For this analysis, we build two synthetic video benchmarks with training splits and exact per-object masks, one on physical plausibility, and one on causes, counterfactuals and counts. We train two state-of-the-art VLMs, Qwen3-VL-8B and InternVL3.5-8B, on the training splits of both benchmarks with a single recipe, varying only which visual tokens they see. We find that object tokens alone fall short of the full-token counterparts, but adding the halo of tokens around each object closes the gap. Our analysis shows that the vision encoder places object information in surrounding tokens, selected by position rather than image content, through their direct attention to the object. Building on these findings, we propose \Halo, a token pruning method that uses a small trained head to predict object locations, keeps those tokens with their halo, and drops all other patches before the vision encoder. Across both synthetic benchmarks and real videos from Perception Test, \Halo performs comparably to the full-token models for both VLMs, with no significant loss in any setting, using about half the tokens and up to twice the training speed.
\end{abstract}

%% file: sec_arxiv/1_intro.tex
\section{Introduction}
\label{sec:intro}

Which object does the duckie toy in \cref{fig:teaser} move first? We can tell by looking at the toys \emph{alone}. 
A video language model (VLM), however, sees the clip as thousands of visual tokens, and its vision encoder mixes information across patches, so a token over the table can carry evidence about a toy.
\emph{Are the tokens over the objects enough for a VLM to answer the question, or does it also need the surrounding tokens?} Intuitively, it is tempting to assume that the object tokens are enough, since they cover everything the question is about. 
In this work, we thus ask how much of what a VLM knows about an object lies in the object's own tokens.

Answering this question requires three things that common video benchmarks \cite{videomme,mvbench,longvideobench,mlvu,egoschema} do not provide: questions whose answer depends on specific objects, exact masks locating each object's tokens and neighbors in every frame, and training splits, so each model can adapt to the token subset it is tested on. These benchmarks also have known shortcuts that bypass the objects. Some questions can be answered from the text alone \cite{tempcore}, and on MVBench a single frame often suffices \cite{tvbench}. We therefore generate two synthetic benchmarks that meet all three requirements, with answers and object masks taken from the simulator's state. \taskP asks whether a clip is physically plausible and, if not, which of 20 kinds of violation it shows, and \taskC asks about collision chains, counterfactuals and counts in scenes with up to 40 similar objects.

We investigate two state-of-the-art open-weight VLMs, Qwen3-VL-8B \cite{qwen3vl} and InternVL3.5-8B \cite{internvl35}.
On the training splits of the two benchmarks, we first train the models on different subsets of tokens.
On both, keeping only the tokens over the objects costs 4--15 points compared to keeping all tokens.
Adding the ring of tokens immediately around each object, which we call its \emph{halo}, brings accuracy close to the full-token result. 
Much of this gain remains when the halo pixels are blanked before encoding, which suggests that halo tokens carry object information because of their position next to the objects, not their pixels.

This raises the question of what a token can contribute when its own pixels show nothing.
To separate what the encoder puts in a token from what a model learns during training, we probe a model trained on full frames. On \taskP, \qwen can identify violations from the halo alone when its encoder has seen the objects, and rarely when the objects are blanked before encoding. Changing only the patches' encoder positions also changes which tokens are useful. Inside the frozen encoder, blanking one object changes the tokens next to it far more than any other background token, on both models and all three benchmarks. 

These observations suggest keeping the objects together with their halo as a simple way to reduce the number of tokens without discarding what the model relies on.
We propose \Halo, a pruning method that does exactly this, using a small trained head to predict object locations.
On the two synthetic benchmarks and real videos from Perception Test \cite{perceptiontest}, this approach retains about half the tokens while achieving accuracy close to that of the full-token models.

Our contributions are:
\begin{itemize}[leftmargin=*,itemsep=2pt,topsep=2pt]
  \item \textbf{An analysis of what a VLM needs to see} to answer questions about specific objects. The objects alone are not enough, and the halo of tokens next to them closes the gap. Using blanked pixels, encoder-position swaps, a trace through the frozen encoder and attention edits inside it, we show that the encoder places each object's information at the positions next to it, regardless of pixel values, through direct attention from those positions to the object (\cref{sec:objects,sec:analysis}).
  \item \textbf{Two video benchmarks} with training splits, exact per-object masks and answers that depend on specific objects, on which pretrained models struggle (\cref{sec:tasks}).
  \item \textbf{\Halo}, a token pruning rule derived from the analysis, compared with existing methods at the same budget on all three benchmarks (\cref{sec:experiments}).
\end{itemize}

%% file: sec_arxiv/2_related.tex
\section{Related Work}
\label{sec:related}

\paragraph{Where information sits in vision transformer tokens.}
Our work studies which tokens a VLM needs to answer questions about an object. That depends on where the encoder and the language model put the information, and a growing body of work maps this out.
Inside a ViT, self-attention aggregates global information from the first layers on, while each token still preserves where in the image it came from~\cite{raghu2021vit_cnn}.
A few tokens take a special role. High-norm tokens in uninformative background regions store global information~\cite{registers,testtime_registers}, carry massive activations and act as attention sinks~\cite{massive_activations}, and in VLMs hold high-level concepts of the image that the language model draws on~\cite{luo2026sink}.
Shi \etal~\cite{shi2026vision} trace a related shortcut, background patches standing in for the semantics of the whole scene, to global attention and coarse supervision.
On the language model's side, visual tokens are used unevenly. A small subset carries the image information the model stores~\cite{basu2024storage}, only about 60\% carry image-specific content~\cite{Fan_2026_CVPR}, and some visual tokens draw high attention yet are irrelevant to the text and can be removed at no cost~\cite{visual_attention_sink}.

Where object information is read from has also been traced. Query tokens hold global image content, while the details of an object are pulled from the image tokens at its location~\cite{kaduri2025whats}, mostly in the middle layers~\cite{crossmodal_flow}.
Close to our question, Schauml\"offel \etal~\cite{mech_localization} trace localization in image VLMs through token interventions, and ablating an object's tokens together with a border one or two tokens wide hurts naming or localizing it more than ablating the object alone \cite{neo_interpret,mech_localization}.
These studies work on images, and the two that ablate a border remove it together with the object, so what the border itself carries, and where that comes from, is not separated out.
We separate the two in video VLMs. We measure how much a single background token carries about a specific object, and we show that the encoder puts it there, that it falls with distance from the object, and that it follows the token's encoder position rather than its pixels.

\paragraph{Object-centric representations.}
The location of object information is one question, and how much detail to retain at each object is another. Object-centric methods represent objects with slots~\cite{slotattention,savi}, one token per tracked trajectory~\cite{trajvit,trajtok}, or region tokens for referring to objects~\cite{pixelrefer,videorefer}.
As a simple form of compression, we average each object's tokens from the frozen encoder into one vector per frame or per clip. Both summaries fall short of keeping the individual object tokens (\cref{tab:ablation}).

\paragraph{Physical reasoning and counting in video.}
Testing where object information sits, and how much of it a model needs, requires tasks whose answers depend on specific objects. Physical reasoning and counting are such tasks.
Synthetic benchmarks probe intuitive physics through violation-of-expectation~\cite{intphys,grasp}, outcome prediction~\cite{physion,vbvrpro}, causal and counterfactual questions about collisions~\cite{clevrer,comphy,craft} and tracking under occlusion~\cite{cater}. Real and generated-video benchmarks test whether models notice, or produce, implausible physics~\cite{ipvbench,videophy,phygenbench,physbench,physicsiq,travl}. Counting benchmarks with controlled numbers, kinds, and backgrounds of objects isolate where VLMs lose count~\cite{count20,vlmcount}.
Ours add training splits, per-object masks, both plausible and implausible clips, and answers that must identify the violation, not only flag it. The training splits and masks let us train one model per input in \cref{sec:objects}.

\paragraph{Visual token reduction.}
Token reduction asks the same question from the cost side, which tokens can go. Our analysis ends with a rule for which tokens to keep, and \cref{sec:experiments} compares it with existing methods, at least one from each family.
\emph{Similarity and redundancy} methods merge or drop tokens that resemble others in the same frame or across frames. DivPrune~\cite{divprune} keeps the most diverse tokens of each frame, DyCoke~\cite{dycoke} and VidCom2~\cite{vidcom2} reduce tokens that repeat across frames, VLM-Pruner~\cite{vlmpruner} merges tokens into a few pivot tokens while keeping the rest spread over the frame, and HoliTom \cite{holitom} merges redundant tokens both before and inside the language model.
\emph{Attention}-based methods keep the tokens the model attends to most, and FlashVID~\cite{flashvid} combines such attention with diversity.
\emph{Pixel-change} methods remove patches before the encoder where nothing changes over time~\cite{rlt,evs,flashgaze}, and our temporal redundancy pruning applies their rule at a fixed budget.
\emph{Learned selection} trains a small model to choose the patches from which the input can be reconstructed, as AutoGaze~\cite{autogaze} does at several scales.
On broad benchmarks, simply downsampling the frames is competitive with these methods~\cite{vtcbench}, and random selection at a matched budget is often hard to beat~\cite{randomprune_acl25,prune_worse_than_random,prune_random_baseline}.
We thus include both baselines in our analysis. %
Except for the pixel-change and learned-selection methods, all of the above methods act after the encoder, so the encoder still processes every patch, and all but AutoGaze are training-free. 
Pruning before the encoder also speeds up training itself, not only inference. 
\cref{sec:supp_related} describes each method in detail.

%% file: sec_arxiv/3_tasks.tex
\section{Benchmarks}
\label{sec:tasks}

\begin{figure}[t]
  \centering
  \includegraphics[width=\linewidth]{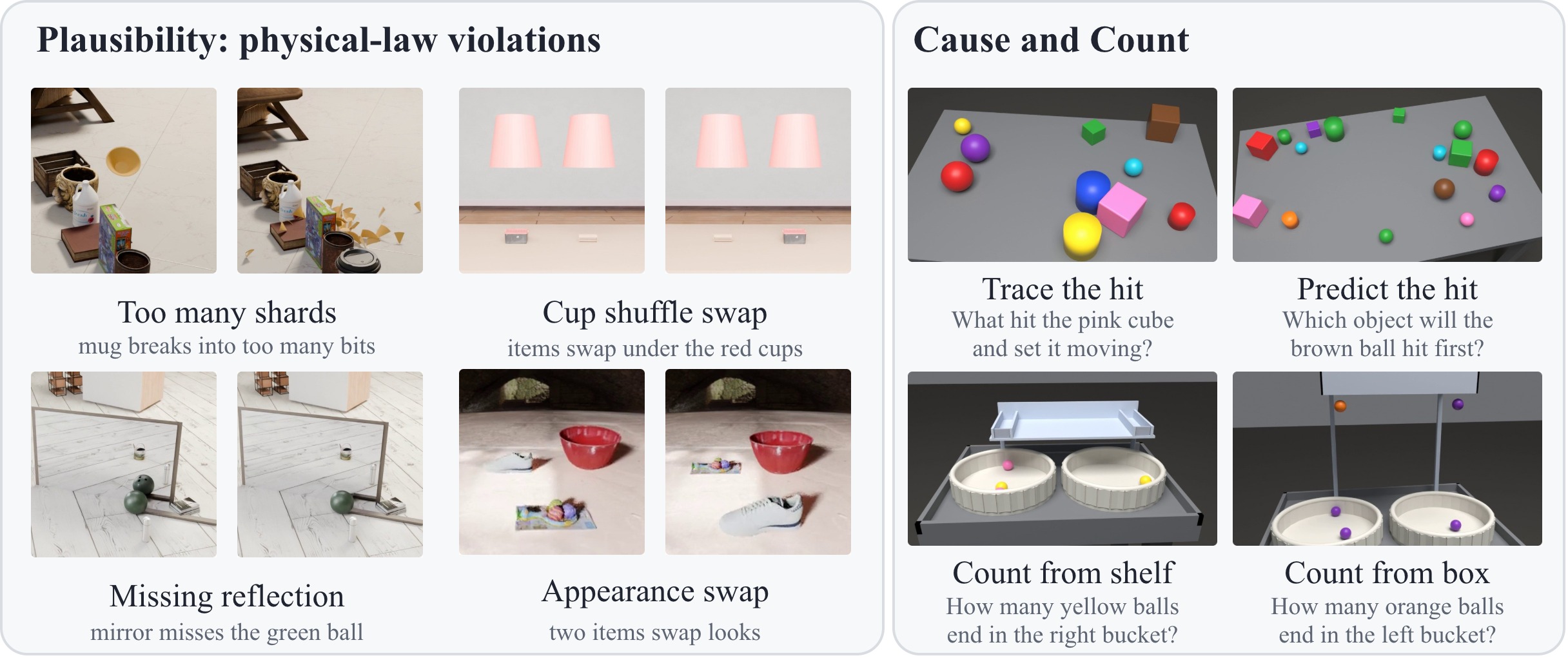}
  \caption{\textbf{The two synthetic benchmarks at a glance.} Left: four of the 20 \taskP categories. Right: the four \taskC categories. Trace the hit and Predict the hit use the same kind of scene, and the counting categories draw from a shelf or a closed box. All 20 \taskP categories: \cref{fig:alltasks_full,tab:categories}.}
  \label{fig:alltasks}
\end{figure}

Isolating which tokens carry object information requires controlled tasks with exact per-object masks and object-grounded answers, while testing beyond synthetic scenes requires real videos. We therefore use two synthetic benchmarks built for this study, \taskP and \taskC, and Perception Test for the real-video evaluation.
\cref{fig:alltasks} shows the synthetic categories and \cref{tab:data} summarizes all three sets. 
Generation details are in \cref{sec:supp_data}.

\begin{table}[t]
  \centering
  \caption{\textbf{Dataset statistics.} \taskP has 1{,}000 plausible and 1{,}000 implausible test clips (50 of each per category). Objects are counted as the masks define them, so built scenes include their apparatus, such as the box, the cups and the slot wall. Perception Test \cite{perceptiontest}: train and validation videos re-split by video, with Segment Anything Model (SAM) \cite{sam2} masks from its object boxes and detected hands.}
  \label{tab:data}
  \footnotesize
  \setlength{\tabcolsep}{2pt}
  \begin{adjustbox}{max width=\linewidth}%
  \begin{tabular}{@{}lccc@{}}
    \toprule
    & \taskP & \taskC & Percept.\ Test \\
    \midrule
    Categories & 20 & 4 & 4 skills \\
    Train clips / QA & 9.6k / 38.2k & 1{,}000 / 5.1k & 6{,}215 / 22.9k \\
    Test clips / QA & 2{,}000 / 2{,}000 & 200 / 1{,}021 & 1{,}000 / 3{,}647 \\ %
    Resolution & 256$^2$ / 832$\times$480 & 832$\times$480 & 852$\times$480 \\
    Input frames per clip & 60 & 60 & 60 \\
    Objects per clip & 2--8 & 3--40 & 14 (median) \\
    Answer types & free text & count, yes/no, & 3-way choice \\
    & & color, object, text & \\
    Per-object masks & simulator & simulator & SAM \\
    \bottomrule
  \end{tabular}%
  \end{adjustbox}
  
\end{table}

\subsection{\taskP: detecting and naming violations}
\label{sec:task_plaus}

\taskP tests whether a model notices that something in a clip breaks a law of physics, and whether it can say what.
It covers 20 categories of violation (four in \cref{fig:alltasks}, all in \cref{fig:alltasks_full}).
Each scene is rendered twice, once as is and once with one law broken, so the two clips differ only in the violation.
In some categories one object misbehaves between one frame and the next, changing color, growing, turning into something else, vanishing, jumping, floating or shaking.
In others the violation can only be seen by remembering the scene, often across an occlusion, as when two objects come out from under each other's shuffled cups, or a lifted box reveals that the objects under it have swapped.
Others break a law of motion or material, as when a ball on a U-shaped ramp never loses height or a dish breaks into far more pieces than it could.
Eleven categories are rendered with Kubric \cite{kubric} at 256$\times$256 from its scanned household objects, and the other nine are built in Blender at 832$\times$480.

\paragraph{Question and metrics.}
The model is asked whether the clip is physically plausible and, if not, what happened, and answers in free text.
An LLM judge (Gemini~3.1~Pro \cite{geminiteam2025geminifamilyhighlycapable}) reads each answer and assigns the violation it describes to one of the 20 categories. On 100 answers, five per category from three models, a human annotator and the LLM judge assigned the same category to every one.
We report accuracy separately on the plausible and implausible clips. %
On an implausible clip, calling it implausible is not enough. The answer counts as correct only if the judge puts it in the right category. This measures violation-category identification, not the affected object's identity.

\subsection{\taskC: causal chains and counts}
\label{sec:task_comp}

\taskC asks several questions about each clip, in scenes whose objects are small, numerous and similar.
Scenes are simulated in PyBullet and rendered in Blender at 832$\times$480.
Four difficulty levels range from a handful of large, distinctly colored objects to 20--40 small, similar ones (\cref{tab:levels}).
\emph{Trace the hit}: a launcher starts a chain of collisions. Questions ask what hit a given object, what started the chain, the chain of hits that made it move, what moved, and what would have happened without a given object, whose label comes from re-running the simulation without it.
\emph{Predict the hit}: the same kind of scene, cut before the hit asked about. What will be hit next?
\emph{Count from shelf} and \emph{Count from box}: balls pushed off a shelf, or objects falling out of a closed box, land in buckets. How many, of which color, ended where?
Short answers are scored by exact match against the simulator, and the free-text chain explanations by an LLM judge (question types and scoring in \cref{sec:supp_comp}).
Unlike benchmarks answerable from text alone, ours need the video (\cref{sec:supp_blind}).

\subsection{Perception Test: real video}
\label{sec:task_ptest}
Perception Test \cite{perceptiontest} consists of scripted real videos, mostly of people handling objects on a table.
Its multiple-choice questions probe four skills (memory, abstraction, physics, semantics) and four types of reasoning (descriptive, explanatory, predictive, counterfactual), with three options each.
We pool its train and validation videos and re-split them by video into 6{,}215 videos with 22{,}885 questions for training and 1{,}000 with 3{,}647 for testing.
Clips average 23\,s, and every model sees 60 frames.
The dataset annotates objects with box tracks.
We turn them into masks with SAM \cite{sam2} and add hands found by a detector (\cref{sec:supp_ptest}).
The clips are close-ups of objects, so the objects and their halo cover about 60\% of the tokens here.

%% file: sec_arxiv/4_reduction.tex
\section{Experimental Setup}
\label{sec:setup}
\label{sec:reduction}

Two questions drive our analysis. Can a VLM answer questions about specific objects from the object tokens alone (\cref{sec:objects}), and if not, where does the missing information lie (\cref{sec:analysis})? \cref{sec:objects} trains one model per \emph{input}, a subset of each frame's tokens used for both training and testing, and \cref{sec:analysis} intervenes on one full-token model at test time. This section defines the models, the tokens and the inputs.

\paragraph{Models.}
We analyze two state-of-the-art VLMs.
Qwen3-VL \cite{qwen3vl} encodes 16\,px patches with a vision transformer that attends over all patches of a frame and merges each 2$\times$2 group into one token, so a token covers a 32$\times$32\,px \emph{cell}, giving 390 tokens per 832$\times$480 frame and 23{,}400 per 60-frame clip.
InternVL3.5 \cite{internvl35} resizes each frame to one 448$\times$448 tile and encodes it into 256 tokens (28$\times$28\,px each, via 14\,px patches and 2$\times$2 pixel shuffle), giving 15{,}360 tokens per clip.
In both, removed tokens leave the remaining ones at their original positions (\cref{sec:supp_schemes}).

\paragraph{Tokens, objects, and the halo.}
\label{sec:schemes}
Token subsets are defined on each frame's grid. For the pre-encoder pruning inputs, a token is kept or dropped as a whole, and its patches are removed together.
An \emph{object} is whatever the masks cover. On the synthetic benchmarks these are the simulator's masks, including devices such as the box, the cups and the ramp, and on Perception Test they are the SAM masks of the annotated objects and of the hands (\cref{sec:tasks}).
On the synthetic benchmarks a token is an \emph{object token} if an object covers at least 3\% of its pixels in that frame, and on Perception Test if any pixel of a SAM mask falls in it. \emph{Background} means every other token.
The \emph{halo} of an object is the ring of tokens next to its object tokens, diagonals included, and the \emph{far background} is every token two or more steps away from any object.
\emph{Blanking} a token keeps it in place but sets its pixels to gray before the encoder, so the token is there but shows nothing. Blanking separates a token's content from its presence at a position, and lets us ask which one the model uses.

\paragraph{Inputs.}
Each input in \cref{tab:ablation} isolates one part of the first question, and a model is trained and tested on each.
\textbf{Full-token} is the reference, and \textbf{objects} keeps the object tokens and nothing else.
\textbf{One token per object per frame} and \textbf{per clip} compress the objects further, averaging each object's tokens into a single vector, as a frozen-encoder stand-in for the trajectory tokenizers of \cref{sec:related}.
\textbf{Full, blank background} keeps every token but blanks the background's pixels, so its tokens stay while their content goes, which separates what the background shows from the tokens it occupies. A \textbf{coarse view}, the whole frame resized to 16 tokens (4$\times$4) and encoded as a small image, keeps the layout of the scene but not its fine detail, so it tests whether a coarse, global summary of the frame is what the objects lack. It is tested on its own, added to the object tokens (\textbf{objects + coarse view}), and added to random tokens at the same budget (\textbf{random + coarse view}), which shows what the coarse view is worth without the objects.
Three inputs test whether the objects need the tokens right next to them. \textbf{Objects + halo} adds the halo, \textbf{objects + blank halo} adds it blanked, so its tokens are there but show nothing, and \textbf{objects + random} adds as many background tokens as the halo has, drawn from the whole background, so the extra tokens are not deliberately placed next to the objects.

\paragraph{Training.}
\label{sec:training}
Every input is trained from the same pretrained checkpoint with the same recipe, LoRA \cite{lora} on the language model and projector with the vision encoder frozen, and we evaluate each run's final checkpoint (\cref{sec:supp_training}).
Every comparison of two inputs is tested for significance on the same items (\cref{sec:supp_stats}).

%% file: sec_arxiv/5_objects.tex
\section{What Does the Model Need to See?}
\label{sec:objects}
\label{sec:ablations}

\begin{table}[t]
  \centering
  \caption{\textbf{Which inputs are enough?} Accuracy (\%) on \taskP's implausible clips and on \taskC, each model trained and tested on the input of its row (\cref{sec:setup}). Pictures: the tokens each input keeps from one frame, yellow for the halo, gray for blanked pixels. \textit{Random} tokens with the coarse view are as many as \textit{Objects + coarse view} keeps.}
  \label{tab:ablation}
  \footnotesize
  \setlength{\tabcolsep}{2pt}
  \newcommand{\abl}[1]{\raisebox{-0.36\height}{#1}}%
  \begin{adjustbox}{max width=\linewidth}%
  \begin{tabular}{@{}c@{\hspace{4pt}}l@{\hspace{6pt}}>{\raggedright\arraybackslash\scriptsize}m{2.7cm} cc cc@{}}
    \toprule
    & & & \multicolumn{2}{c}{\taskP} & \multicolumn{2}{c}{\taskC} \\
    \cmidrule(lr){4-5}\cmidrule(lr){6-7}
    \multicolumn{2}{@{}l}{Input} & What the model sees & Qwen3-VL & InternVL & Qwen3-VL & InternVL \\
    \midrule
    \abl{\includegraphics[height=2.1em]{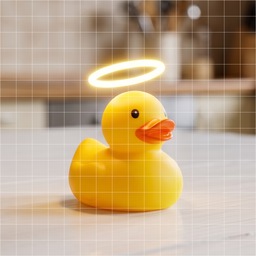}}         & Full-token             & every token                                        & 86.3 & 79.4 & 71.1 & 75.4 \\
    \abl{\includegraphics[height=2.1em]{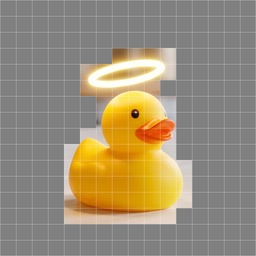}}             & Full, blank background & every token, background pixels gray                & 89.0 & 79.8 & 74.0 & 72.8 \\
    \midrule
    \abl{\includegraphics[height=2.1em]{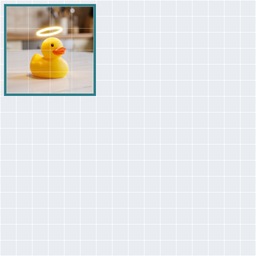}}         & Coarse view            & whole frame resized to 16 tokens (4$\times$4)      & 79.4 & 43.5 & 48.7 & 42.7 \\ %
    \abl{\includegraphics[height=2.1em]{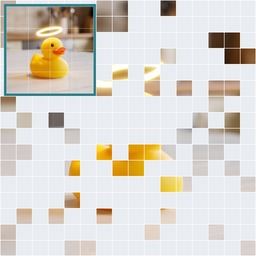}}  & Random + coarse view   & random tokens + whole frame resized to 16 tokens & 77.1 & 37.6 & 54.8 & 52.8 \\
    \midrule
    \abl{\includegraphics[height=2.1em]{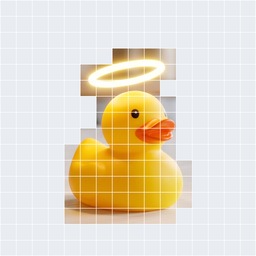}}        & Objects                & object tokens only                                 & 81.9 & 64.8 & 59.7 & 70.1 \\
    \abl{\includegraphics[height=2.1em]{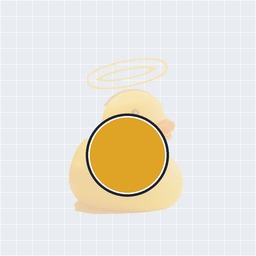}}     & One token per object   & each object's tokens averaged into one, per frame  & 75.4 & 58.1 & 22.3 & 68.2 \\ %
    \abl{\includegraphics[height=2.1em]{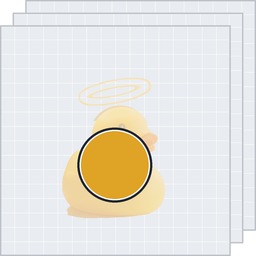}}      & One token per object per clip & each object's tokens averaged into one for the whole clip & 54.7 & 0.0 & 57.2 & 55.7 \\
    \abl{\includegraphics[height=2.1em]{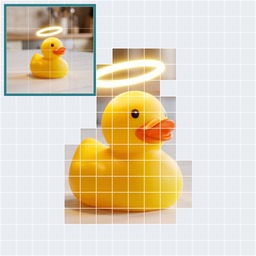}} & Objects + coarse view  & object tokens + whole frame resized to 16 tokens & 88.9 & 58.9 & 63.3 & 70.6 \\
    \abl{\includegraphics[height=2.1em]{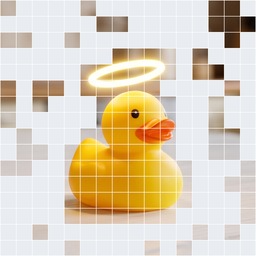}}      & Objects + random       & object tokens + as many random background tokens as the halo has & 83.3 & 74.4 & 70.7 & 70.5 \\ %
    \midrule[\heavyrulewidth]
    \abl{\includegraphics[height=2.1em]{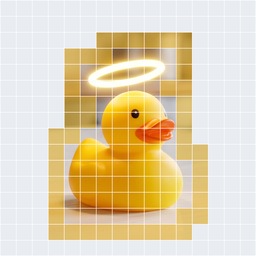}}             & \textbf{Objects + halo} & object tokens + all adjacent tokens               & 85.2 & 79.7 & 73.3 & 75.2 \\
    \abl{\includegraphics[height=2.1em]{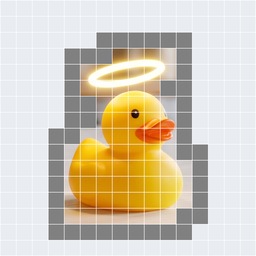}}           & Objects + blank halo   & halo positions kept, its pixels gray               & 86.3 & 75.1 & 71.1 & 74.3 \\
    \bottomrule
  \end{tabular}%
  \end{adjustbox}
  
\end{table}

Using the inputs of \cref{sec:setup}, we ask which visual tokens suffice once a model is trained with them.
We train both VLMs on each synthetic benchmark, one run per token subset, and test each run with the same token subset on the test split.

\paragraph{The objects alone are not enough.}
With \emph{objects} alone, the model recovers most of the accuracy but falls 4 to 15 points short of \emph{full-token} on both benchmarks and both models.
On \taskP, the model still flags most violations but more often describes the wrong one (\cref{sec:supp_percat}).
Compressing the objects further loses far more. With \emph{one token per object per clip}, \internvl identifies no violation and \qwen two thirds as many, and \emph{one token per object per frame} still trails \emph{objects} on both benchmarks (\cref{tab:ablation}). %
The remaining inputs test three candidates for what the objects lack: the background's content, extra token capacity, and the position of the extra tokens.

\paragraph{The background's content is not what the objects lack.}
The first candidate is what the background shows. Without it, the model loses little, as \emph{full, blank background} ties or beats \emph{full-token} in three of the four settings and is under 3 points behind in the fourth. Outside the objects, then, the tokens themselves appear to matter more than what they show.
Consistent with this, a coarse summary of the scene does not replace the background's tokens. Compared with \emph{objects}, \emph{objects + coarse view} helps \qwen on \taskP but hurts \internvl, and it trails \emph{full-token} on \taskC. The \emph{coarse view} alone, or as \emph{random + coarse view}, trails \emph{full-token} by 7 to 42 points.
The next two candidates test which background tokens matter.

\paragraph{The halo closes the gap.}
\emph{Objects + halo} comes within about one point of \emph{full-token} on both benchmarks and both models, and ahead of it in two of the four settings.
Most of what the halo adds does not come from its pixels. \emph{Objects + blank halo} keeps over 69\% of the halo's gain over \emph{objects} in every setting, and the real pixels add up to 4.6 points on top.
\emph{Objects + random} separates the second candidate, extra tokens, from the third, their position. Random tokens help in two of the four settings, but in every one they stay 1.9 to 5.3 points short of \emph{objects + halo} and short of \emph{full-token}. What closes the gap is not extra tokens but tokens next to the objects. \cref{sec:analysis} asks what these tokens carry.

%% file: sec_arxiv/6_analysis.tex
\section{Why Do the Objects Alone Fall Short?}
\label{sec:analysis}

\cref{sec:objects} shows that adding the halo recovers the full-token model's accuracy, largely even when its pixels are blank. The random-token control suggests that extra capacity alone does not explain this consistently across models. We now ask what information the halo carries and how it gets there.
Our hypothesis is that the vision encoder, which attends across the whole frame, places part of what it knows about each object in the tokens around it, so that a model without those tokens loses that part.
\cref{tab:ablation} cannot test this directly. Each of its models was trained on its own input, so a difference between two of them mixes what the tokens contain with what each model learned to do with them.
To isolate the information available to a fixed model, we take the full-token model and change only which tokens its encoder and language model see at test time.
Every test is run on both benchmarks and both models, except the attention block, which is run on \qwen, and every effect points the same way in all settings, though its magnitude varies. The tables and figures report all four and the text follows \qwen on \taskP as its running example, and \cref{sec:supp_analysis} gives a statistical test for every comparison.

\begin{table}[t]
  \centering
  \caption{\textbf{Where does a fixed model keep what it knows about the objects?} Accuracy (\%) on \taskP's implausible clips and on \taskC for the full-token model when the language model is shown only some of its tokens, at their original positions. \emph{All}: the encoder sees the whole frame. \emph{Listed only}: every other token's pixels are blanked before the encoder (for halo only, the object tokens). The language model sees the same tokens in both columns and only the encoder's input differs, so the gap is what the encoder put into the listed tokens from the rest of the frame. \emph{All background}: halo plus far background (\cref{sec:setup}). On \taskC, 299 of the 1{,}021 questions are yes/no, so a model that sees nothing useful still scores about 25\%.}
  \label{tab:hide}
  \scriptsize
  \setlength{\tabcolsep}{2.5pt}
  \begin{adjustbox}{max width=\linewidth}%
  \begin{tabular}{@{}l@{\hspace{5pt}}l cc cc cc cc@{}}
    \toprule
    & & \multicolumn{4}{c}{\taskP} & \multicolumn{4}{c}{\taskC} \\
    \cmidrule(lr){3-6}\cmidrule(lr){7-10}
    & & \multicolumn{2}{c}{Qwen3-VL} & \multicolumn{2}{c}{InternVL} & \multicolumn{2}{c}{Qwen3-VL} & \multicolumn{2}{c}{InternVL} \\
    \cmidrule(lr){3-4}\cmidrule(lr){5-6}\cmidrule(lr){7-8}\cmidrule(lr){9-10}
    & & \multicolumn{8}{c}{\emph{Pixels the encoder sees}} \\
    & Tokens the language model sees & all & listed only & all & listed only & all & listed only & all & listed only \\
    \midrule
    A & Full-token model & 86.3 & -- & 79.4 & -- & 71.1 & -- & 75.4 & -- \\
    \rowcolor{oursbg} B & Objects + halo & 86.9 & 85.6 & 77.6 & 74.7 & 70.8 & 70.0 & 74.6 & 73.3 \\
    C & Objects only & 80.0 & 65.8 & 67.9 & 59.1 & 68.9 & 67.6 & 70.8 & 69.5 \\
    D & Halo only & 61.0 & 7.2 & 26.7 & 6.6 & 60.0 & 36.5 & 37.4 & 29.6 \\
    E & All background & 62.1 & 6.8 & 28.1 & 5.2 & 65.7 & 37.3 & 38.5 & 29.0 \\
    F & Far background only & 22.2 & 2.9 & 1.6 & 1.3 & 48.2 & 22.4 & 23.5 & 22.0 \\
    \bottomrule
  \end{tabular}%
  \end{adjustbox}
  
\end{table}

\begin{figure*}[t]
  \centering
  \includegraphics[width=\linewidth]{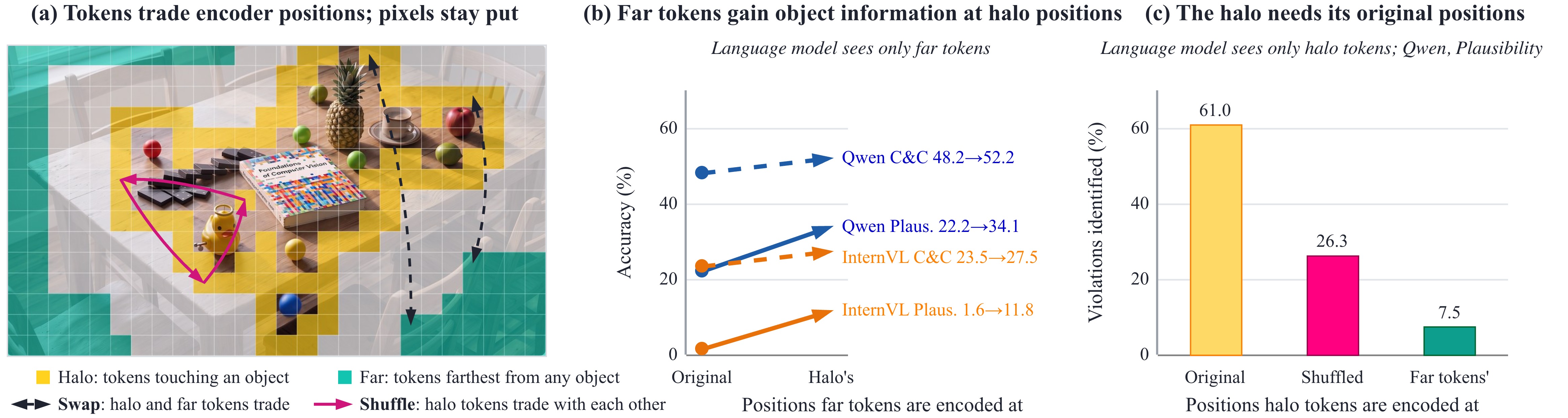}
  \caption{\textbf{Changing encoder positions, with pixels fixed, changes which tokens carry object information.} Test-time changes to the full-token model, in which only the encoder position of each token changes. (a)~\emph{Swap}: halo tokens trade encoder positions with the tokens farthest from the objects. \emph{Shuffle}: halo tokens trade positions among themselves, once per clip. (b)~Shown only the far tokens, the model does better when they are encoded at the halo's positions. (c)~Shown only the halo, \qwen identifies 61.0\% of \taskP violations, 26.3\% with the halo's positions shuffled, and 7.5\% with the far tokens' positions.}
  \label{fig:swap}
\end{figure*}

\paragraph{Background tokens carry object information.}
If the encoder places object information in background tokens, two predictions follow. Background tokens alone should support answers about the objects, and they should cease to do so once the encoder has not seen the objects. \cref{tab:hide} tests both. The language model is shown a subset of tokens at their original positions, and the two columns differ only in whether the pixels of the hidden tokens were visible to the encoder (\emph{all}) or blanked before it (\emph{listed only}). The difference between the columns therefore measures what the encoder transferred into the listed tokens from the rest of the frame.
Shown \emph{all background} (row E), \qwen identifies the violation in 62.1\% of implausible clips. With the objects blanked before the encoder, the same tokens identify 6.8\%. The background's own pixels thus account for little of what its tokens convey about the objects.

\paragraph{Object information is concentrated in the halo.}
Whether the information is spread across the background or localized determines whether a compact subset of tokens can retain it. \emph{Halo only} (row D), 16\% of all tokens, identifies as many violations as \emph{all background} (61.0\% against 62.1\%), and falls to 7.2\% when the objects are blanked. \emph{Far background only} (row F), although it comprises more tokens, identifies 22.2\%.
Conversely, with only the objects and their halo encoded and everything else blanked (row B), the model identifies 85.6\% of violations, against 86.3\% with every token and 65.8\% for \emph{objects only} under the same condition (row C). The same ordering holds on \taskC and for \internvl, with smaller margins.

\begin{figure*}[!t]
  \centering
  \includegraphics[width=\linewidth]{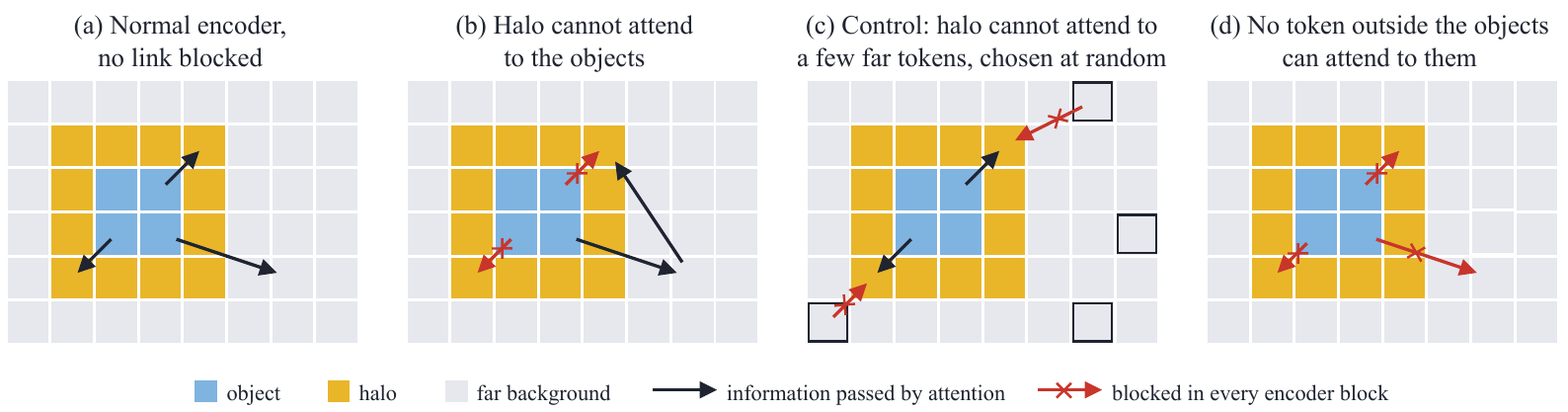}
  \caption{\textbf{Blocking attention inside the encoder.} Each panel shows one frame's tokens. Arrows show information passed by attention, from the attended token to the attending one, in every encoder block. (b) cuts only the direct links from the objects to their halo, and indirect routes through other tokens stay open. (c) cuts as many links from the halo to far tokens chosen at random. (d) cuts every link from the objects. With the language model shown only the halo, \qwen identifies 61.0\% of \taskP violations in (a), 59.0\% in (c), 9.5\% in (b) and 9.2\% in (d). All four measures are in \cref{tab:attnblock}.}
  \label{fig:attnblock}
\end{figure*}

\paragraph{Object information follows encoder position, not pixels.}
Halo tokens differ from distant ones in two respects, what their patches depict and where they lie relative to an object. To separate the two, we hold every pixel fixed and change only the position at which each token's patches are encoded (\cref{fig:swap}a). Token order and the language model's positions are unchanged.
Exchanging the positions of the halo tokens with those of the farthest tokens moves the information with the positions. Far tokens encoded at halo positions identify 34.1\% of violations rather than 22.2\%, with gains in the other three settings as well (\cref{fig:swap}b). The swap also makes \qwen call more clips implausible, but the share of scenes in which it both accepts the plausible clip and identifies the violation still rises (\cref{tab:leak}). Halo tokens encoded at far positions identify 7.5\% rather than 61.0\% (\cref{fig:swap}c).
To test whether proximity to an object is sufficient, we further permute positions within the halo, so that every token remains adjacent to an object. Accuracy still falls, to 26.3\%. What a token carries therefore depends on its exact position, not merely on nearness to an object.

\begin{figure}[tb]
  \centering
  \includegraphics[width=\linewidth]{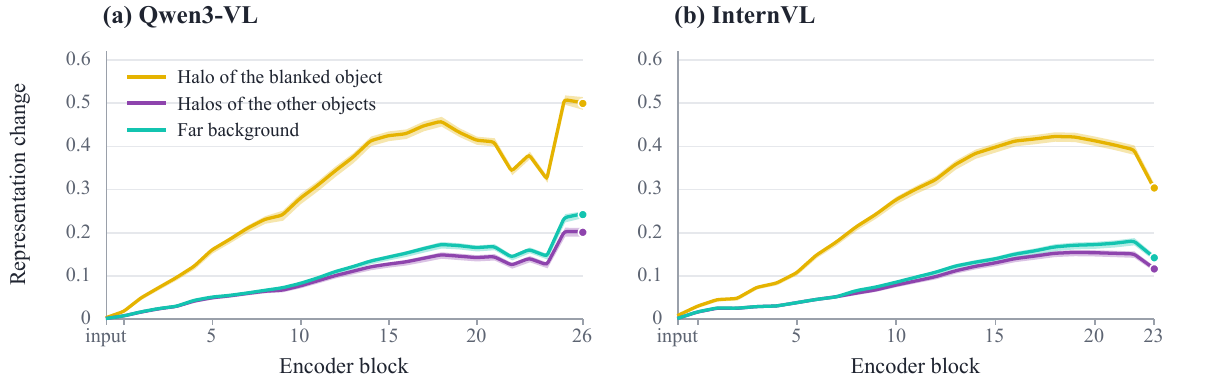}
  \caption{\textbf{Inside the frozen encoder, blanking one object changes the tokens next to it most.} One object is blanked, its pixels set to gray, the frame passes through the encoder with and without that object, and after each block we measure how far each token's vector moved between the two runs, relative to the block's mean token norm. The blanked object's halo moves about three times as far as the other objects' halos, which move no more than the far background. Curves: means over 100 \taskP, 100 \taskC and 100 Perception Test clips (each benchmark separately in \cref{fig:trace_bench}). Shaded: 95\% confidence bands for those means, from resampling the clips.}
  \label{fig:trace}
\end{figure}

\begin{table*}[t]
  \centering
  \caption{\textbf{Objects + halo, found by a trained head, performs comparably to the full-token model on every benchmark with about half the tokens, while every pruning baseline at the same budget falls short on at least one.} Accuracy (\%). \Halo is never more than 1.5 points below the full-token model, never significantly lower, and significantly higher in one (\cref{tab:equiv}). Trained with masks, it is tested with predicted locations capped at the mask-derived per-frame budget. \taskP: 1{,}000 plausible and 1{,}000 implausible test clips, answers counting only if they name the violation. \taskC: 1{,}021 questions. Perception Test: 3{,}647 questions on 1{,}000 real videos, video-disjoint split, chance 33.3\%. \emph{Speed-up}: training step time relative to full-token (\cref{tab:cost}). \emph{Tokens}: mean per clip on \qwen (\cref{tab:budget}), a share kept by every baseline but the coarse view and AutoGaze. Breakdowns, with \Halo on ground-truth masks: \taskP by measure in \cref{tab:plaus_full}, \taskC by question family in \cref{tab:comp_full}, Perception Test by skill in \cref{tab:ptest}.}
  \label{tab:main}
  \footnotesize
  \setlength{\tabcolsep}{2.6pt}
  \begin{adjustbox}{max width=\textwidth}%
  \begin{tabular}{@{}l c r >{\hspace{2pt}}c c c c<{\hspace{3pt}} >{\hspace{3pt}}c c<{\hspace{3pt}} >{\hspace{3pt}}c c@{}}
    \toprule
    & & & \multicolumn{4}{c}{\taskP} & \multicolumn{2}{c}{\taskC} & \multicolumn{2}{c}{Perception Test} \\
    & & & \multicolumn{2}{c}{(plausible)} & \multicolumn{2}{c}{(implausible)} & \multicolumn{2}{c}{(accuracy)} & \multicolumn{2}{c}{(accuracy)} \\
    \cmidrule(r){4-5}\cmidrule(lr){6-7}\cmidrule(lr){8-9}\cmidrule(l){10-11}
    & Training & & & & & & & & & \\
    Method & speed-up & Tokens & Qwen3-VL & InternVL & Qwen3-VL & InternVL & Qwen3-VL & InternVL & Qwen3-VL & InternVL\\
    \midrule
    Pretrained, zero-shot & & 20{,}074 & 99.5 & 96.7 & 0.9 & 0.4 & 39.7 & 32.6 & 73.1 & 73.7 \\
    \midrule
    \multicolumn{11}{@{}l}{\color{trainedfg}\emph{Trained with the same recipe}} \\
    Full-token model & 1.0$\times$ & 20{,}074 & 96.8 & 99.5 & 86.3 & 79.4 & 71.1 & 75.4 & 86.2 & 83.7\\
    \rowcolor{oursbg} \textbf{\Halo (ours)} & 2.0$\times$ & 9{,}655 & 95.7 & 98.9 & 84.8 & 78.3 & 73.6 & 74.8 & 85.8 & 85.4\\ %
    Coarse view only & 4.1$\times$ & 960 & 93.2 & 99.6 & 79.4 & 43.5 & 48.7 & 42.7 & 75.1 & 64.8\\ %
    Temporal redundancy pruning \cite{rlt,evs,flashgaze} & 2.0$\times$ & 9{,}655 & 96.1 & 99.5 & 83.4 & 71.4 & 69.7 & 73.9 & 86.3 & 84.2\\ %
    AutoGaze \cite{autogaze} & 4.3$\times$ & own & 72.8 & 99.5 & 64.8 & 43.8 & 34.7 & 45.0 & 67.1 & 70.7\\ %
    DivPrune \cite{divprune} & 1.7$\times$ & 9{,}655 & 93.4 & 99.9 & 86.5 & 66.7 & 68.5 & 68.5 & 86.5 & 84.5\\ %
    \midrule
    \multicolumn{11}{@{}l}{\color{freefg}\emph{Training-free, applied to the full-token model}} \\
    FlashVID \cite{flashvid} & N/A & 9{,}655 & 93.7 & 95.9 & 80.3 & 66.8 & 69.7 & 67.9 & 85.6 & 83.2\\
    VidCom2 \cite{vidcom2} & N/A & 9{,}655 & 85.9 & 99.1 & 79.7 & 72.4 & 69.0 & 72.4 & 85.7 & 83.1\\
    DyCoke \cite{dycoke} & N/A & 9{,}655 & 78.1 & 86.8 & 78.0 & 61.0 & 71.3 & 71.1 & 84.6 & 81.5\\
    VLM-Pruner \cite{vlmpruner} & N/A & 9{,}655 & 65.8 & 94.6 & 73.8 & 72.2 & 67.2 & 69.6 & 85.3 & 82.7\\
    HoliTom \cite{holitom} & N/A & 9{,}655 & 38.7 & 70.3 & 61.2 & 44.2 & 58.9 & 56.1 & 78.8 & 76.6\\
    \bottomrule
  \end{tabular}%
  \end{adjustbox}
  
\end{table*}

\paragraph{A halo holds information about its own object, not about every object.}
The preceding tests measure what the language model can read from a token, and the permutation suggests, without establishing, that the information at a halo position is specific to the adjacent object. We therefore examine the encoder directly, with no language model and no training involved. We blank a single object, setting its pixels to gray as in \cref{tab:ablation}, pass the frame through the frozen encoder with and without it, and record after each block how far every token's vector moves between the two runs (\cref{fig:trace}). Only that object's pixels differ and every position is unchanged, so any change in a background token's vector comes from the encoder mixing information across positions.
The halo of the blanked object begins to move in the first blocks and, by the middle of the encoder, has moved about three times as far as the halos of the other objects, which move no more than the far background. This holds for both encoders, and on the real videos of Perception Test as on the synthetic clips.

\paragraph{The information arrives by direct attention.}
The trace shows where an object's information ends up, but not how it gets there or whether the language model depends on that route. Direct attention from the halo to the object's patches, a chain through other background tokens, or diffuse mixing that the halo picks up by sitting next to the object would all move the halo's vectors alike. To separate these, we cut specific attention links inside the frozen encoder, in every block, and show the language model only the halo, as in row D of \cref{tab:hide} (\cref{fig:attnblock}). Pixels, positions and the language model's input are unchanged, and with nothing cut the answers are identical to row D.
When the halo cannot attend to the object patches, \qwen's identification on \taskP falls from 61.0\% to 9.5\%, close to the 7.2\% obtained when the objects are blanked before the encoder, although every indirect route stays open. Cutting those routes as well, so that no token outside the objects attends to them, gives 9.2\%. Cutting as many links from the halo to randomly chosen far tokens leaves 59.0\% ($p=0.11$, against $p<10^{-119}$ for either object block). On \taskC the same cuts take the halo-only model from 60.0\% to 37.8\% and 39.2\%, within three points of blanking the objects (36.5\%), and the random control leaves it at 61.2\%. The halo receives the objects' information almost entirely by attending to them directly. %

\paragraph{Interpretation and scope.}
Taken together, these results indicate that object-dependent information is represented preferentially at the encoder positions next to that object, and that the language model draws on it there. This is consistent with \cref{sec:objects}, where a blank halo recovers most of the gap because it keeps the positions where this information lands, and the same number of tokens placed elsewhere helps less. Blocking the halo's attention to the object patches removes almost all of this information, so it reaches the halo through direct local attention.
Two caveats apply. Inputs with exchanged or permuted positions lie outside the encoder's training distribution, so part of the loss they incur may reflect disruption rather than relocation of information. The attention block changes no input, and its control shows that cutting as many other links costs little. And the encoder measurement captures change in a representation, not its usability by the language model, for which \cref{tab:hide} and the attention block provide the complementary evidence.
Distant tokens also carry some object information, but \cref{sec:objects} shows that retaining them is not required. \cref{sec:experiments} turns this finding into a pruning rule, replaces the masks with a predictor, and tests it on all three benchmarks.

%% file: sec_arxiv/7_experiments.tex
\section{From Analysis to Token Pruning}
\label{sec:experiments}

\paragraph{From the halo to a pruning rule.}
The analysis identifies a compact input that preserves task performance, the object tokens and their halo. We now test whether this input remains effective when a learned head selects the objects, including on real video.
Keeping exactly those and dropping every other patch before the encoder is a pruning rule, which we call \Halo.
Because the patches never reach the encoder, it saves the encoder's compute as well as the language model's, in training as well as at test time.

\paragraph{Finding the objects without masks.}
\label{sec:head}
\Halo needs to know which tokens cover objects.
The models are trained with the benchmark masks. At test time the ground-truth masks are never used to select token locations. Selection relies entirely on the object locations predicted by a learned head, and the masks supply only the per-frame token budget that keeps the comparison controlled. We also evaluate without this budget.
The head is a small MLP on the features of the frozen \qwen vision encoder, run once per frame at reduced resolution (\cref{sec:supp_maskfree}), and gives one score per token, resampled to the model's token grid.
It is trained to predict whether any object pixel falls in a token, on the videos and masks of our three benchmarks' training splits, plus two public segmentation datasets, UVO \cite{uvo} and VIPSeg \cite{vipseg}, added for real video.
At test time a positive score marks an object token, and its halo is added as in training. The cap restricts this prediction to the mask-based budget, dropping the lowest scores first, halo tokens before object tokens. It controls how many tokens are kept, not which. Without the cap, which is the fully mask-free setting, the head keeps 1.1--1.5 times as many tokens, accuracy stays within one point of the capped results, and inference takes 8\% longer, still a third below the full-token model on the same GPU (\cref{sec:supp_maskfree,tab:cost}).

\paragraph{Baselines and budget matching.}
Temporal redundancy pruning, DivPrune, AutoGaze and the coarse view are trained on their own input. The five training-free methods are applied to the trained full-token model at test time.
Temporal redundancy pruning matches \Halo's token count per clip, DivPrune its count per frame, and the training-free methods the fraction of tokens it keeps per model and benchmark, 30 to 65\%. AutoGaze sets its own budget and the coarse view uses 16 per frame (\cref{tab:budget}).

\paragraph{Accuracy and cost against the full-token model.}
With predicted object tokens, \Halo is never significantly below the full-token model, and on Perception Test with \internvl it is significantly above, with about 40\% of the tokens on the synthetic benchmarks and 60\% on Perception Test (\cref{tab:main}).
Using the head's predicted locations instead of the ground-truth masks changes \Halo's accuracy by at most 1.4 points (\cref{sec:supp_maskfree}). Against the full-token model, \Halo is never more than 1.5 points behind on any benchmark and model, and ahead on two, with intervals in \cref{tab:equiv}. %
Dropping patches before the encoder reduces training time. On \taskC, \Halo trains at 59 s per step against 115 for the full-token model on \qwen, and at 29 against 54 on \internvl (\cref{tab:cost}). Those runs fed the GPUs from a single loader thread. With four loader workers and eight threads per rank, both speed up, to 44 against 96 s per step on \qwen, and the ratio rises to 2.2.
The head itself, including its pass through the frozen \qwen encoder, which for \internvl is a second encoder, costs 0.22 s per \taskP clip on an H200, decoding included, computed once per clip and reused in every training epoch (\cref{tab:cost}).
Inference per clip, dominated by writing the answer, falls from 2.6 to 2.0 s, or to 2.2 s with the head's time counted (\cref{tab:cost}).

\paragraph{Comparison at a matched budget.}
Temporal redundancy pruning is competitive on real video. On Perception Test with \qwen it scores 86.3\%, against 85.8\% for \Halo and 86.2\% for the full-token model. The selectors differ more on \taskP. With \internvl, temporal pruning identifies 71.4\% of violations, against 78.3\% for \Halo and 79.4\% with all tokens. DivPrune trails the full-token model on \internvl's \taskP and on \taskC for both, AutoGaze and the coarse view trail it everywhere, and the five training-free methods fall short of it on violation identification for both VLMs (\cref{tab:main}).

\paragraph{Training on \Halo's input matters.}
Used as a training-free method, that is, giving the full-token model \Halo's input only at test time, with tokens taken from the ground-truth masks, it keeps up on \qwen's \taskP but trails the trained \Halo by 3 to 7 points in the other three synthetic settings (\cref{sec:supp_trainfree}).

%% file: sec_arxiv/8_conclusion.tex
\section{Conclusion}
\label{sec:conclusion}

We asked whether a VLM, like a person, can answer questions about specific objects from the objects alone.
Almost. The objects carry most of what it needs, but in two ViT-based VLMs part of what the encoder knows about an object sits in the halo of tokens next to it, and which tokens carry that information follows their positions in the encoder rather than their pixels, since they attend to the object directly.
Keeping the objects with their halo, found by a small trained head, is a pruning rule comparable to the full-token model on three benchmarks and two vision encoders, with no significant loss in any setting, at half the tokens and up to twice the training speed.

\paragraph{Limitations.}
We study two frozen ViT encoders, neither with register tokens \cite{registers}.
The attention block is run on one encoder.
The models are trained with the benchmark masks and only tested with predicted object tokens, and the per-frame budget of the prediction is still taken from the masks (\cref{sec:head}).
Each input is trained once, so our confidence intervals do not cover the randomness of training.

\paragraph{Acknowledgments.}
This research was partially funded by the Ministry of Education and Science of Bulgaria (support for INSAIT, part of the Bulgarian National Roadmap for Research Infrastructure).

%% file: sec_arxiv/X_suppl_v2.tex
\clearpage
\setcounter{page}{1}
\maketitlesupplementary
\crefalias{section}{suppsection}\crefalias{subsection}{suppsection}
\crefalias{table}{supptable}\crefalias{figure}{suppfigure}
\crefname{supptable}{Tab.}{Tabs.}\Crefname{supptable}{Table}{Tables}
\crefname{suppfigure}{Fig.}{Figs.}\Crefname{suppfigure}{Figure}{Figures}
\crefname{suppsection}{Sec.}{Secs.}\Crefname{suppsection}{Section}{Sections}
\crefformat{table}{Tab.~#2#1#3 of the main paper}\Crefformat{table}{Table~#2#1#3 of the main paper}
\crefformat{figure}{Fig.~#2#1#3 of the main paper}\Crefformat{figure}{Figure~#2#1#3 of the main paper}
\crefformat{section}{Sec.~#2#1#3 of the main paper}\Crefformat{section}{Section~#2#1#3 of the main paper}
\definecolor{tabline}{RGB}{205,209,218}
\newcommand{\hd}[1]{\begin{tabular}[c]{@{}c@{}}#1\end{tabular}}
\definecolor{tabshade}{RGB}{236,238,243}%
\makeatletter\setlength{\@fptop}{0pt}\setlength{\@fpsep}{10pt}\setlength{\@fpbot}{0pt plus 1fil}\makeatother %

\paragraph{Contents.}
\begin{itemize}\setlength{\itemsep}{1pt}
  \item \hyperref[sec:supp_related]{\textbf{Sec.~\ref{sec:supp_related}}\quad Token reduction methods in detail}
  \item \hyperref[sec:supp_data]{\textbf{Sec.~\ref{sec:supp_data}}\quad Benchmark details}
  \begin{itemize}[label={},leftmargin=1.5em,topsep=0pt,itemsep=0pt,parsep=0pt]
    \item \hyperref[sec:supp_plaus]{\ref{sec:supp_plaus}\quad\taskP}
    \item \hyperref[sec:supp_comp]{\ref{sec:supp_comp}\quad\taskC}
    \item \hyperref[sec:supp_ptest]{\ref{sec:supp_ptest}\quad Perception Test}
    \item \hyperref[sec:supp_blind]{\ref{sec:supp_blind}\quad Benchmark robustness to text-only shortcuts}
  \end{itemize}
  \item \hyperref[sec:supp_schemes]{\textbf{Sec.~\ref{sec:supp_schemes}}\quad Models and inputs}
  \item \hyperref[sec:supp_stats]{\textbf{Sec.~\ref{sec:supp_stats}}\quad Extended results and breakdowns}
  \item \hyperref[sec:supp_maskfree]{\textbf{Sec.~\ref{sec:supp_maskfree}}\quad Further experiments with \Halo}
  \begin{itemize}[label={},leftmargin=1.5em,topsep=0pt,itemsep=0pt,parsep=0pt]
    \item \hyperref[sec:supp_predicted]{\ref{sec:supp_predicted}\quad\Halo with predicted object tokens}
    \item \hyperref[sec:supp_trainfree]{\ref{sec:supp_trainfree}\quad Can \Halo be training-free?}
  \end{itemize}
  \item \hyperref[sec:supp_analysis]{\textbf{Sec.~\ref{sec:supp_analysis}}\quad Analysis of the halo's role: details, further results and statistical tests}
  \item \hyperref[sec:supp_cost]{\textbf{Sec.~\ref{sec:supp_cost}}\quad Measured training and inference cost}
\end{itemize}

\section{Token reduction methods in detail}
\label{sec:supp_related}
Methods that shorten a VLM's visual sequence differ in when they act and in what signal picks the tokens: \textbf{attention} (FastV \cite{fastv}, SparseVLM \cite{sparsevlm}, VisionZip \cite{visionzip}), \textbf{similarity and redundancy} (ToMe \cite{tome}, LLaVA-PruMerge \cite{prumerge}, DivPrune \cite{divprune}, DyCoke \cite{dycoke}, FastVID \cite{fastvid}, VidCom2 \cite{vidcom2}, HoliTom \cite{holitom}, FlashVID \cite{flashvid}), \textbf{pixel change} (Run-Length Tokenization \cite{rlt}, Efficient Video Sampling \cite{evs}, FlashGaze \cite{flashgaze}, PixelPrune \cite{pixelprune}), \textbf{learned selection} (AutoGaze \cite{autogaze}) and \textbf{object-centric tokens} \cite{slotattention,savi,trajvit,trajtok,pixelrefer,videorefer}.
Almost all act after the encoder, so the encoder still processes every patch, and few are used during training \cite{patchdropout,flip,dualspeed,rescueprune}.
Several studies report that random selection at a matched budget is hard to beat \cite{randomprune_acl25,prune_worse_than_random,prune_random_baseline}, that downsampling competes with published methods \cite{vtcbench}, and that FLOPs misstate latency \cite{randomprune_acl25}, which is why \cref{tab:main} includes the coarse view and reports measured wall-clock.
Below, each method of \cref{tab:main} as we ran it. Budgets are matched to \Halo's token share for each model and benchmark (\cref{tab:budget}), except where noted.

\paragraph{Trained on their own input.}
\emph{Temporal redundancy pruning} is the pixel-change family in its simplest form, in the spirit of Run-Length Tokenization and Efficient Video Sampling. For every cell of every frame we take the mean absolute change of its pixels since the previous frame, keep the first frame whole, at least one cell per frame, and then the highest-change cells of the clip until \Halo's count for that clip is reached. The cells are dropped before the encoder, as \Halo's are, and the model is trained on this input with our recipe.
\emph{AutoGaze} \cite{autogaze} is a small model, trained without object labels, that decides for each frame which patches are worth encoding, choosing among patches at four scales that each tile the whole frame, from a 2$\times$2 to a 14$\times$14 grid. We run the pretrained AutoGaze on 16-frame chunks and feed its chosen patches to the encoder as tokens. Each selected patch is resized to one cell and encoded at a free cell position, so a coarse-scale pick covers up to a quarter of the frame in one token. Its budget is its own, since its budget knob does not control the kept count, and the model is trained on this input.
\emph{DivPrune} \cite{divprune} keeps the most diverse subset of tokens: after the encoder, per frame, it greedily selects the tokens that are least similar to those already selected (the published max-min rule on cosine similarity), with the count per frame set to \Halo's. The kept tokens keep their positions in the language model, and the model is trained on this input.
\emph{Coarse view only} is our own control, the whole frame resized to 4$\times$4 cells per frame (\cref{sec:setup}).
\emph{One token per object}, per frame or per clip, is our second control, in the spirit of TrajViT \cite{trajvit}: after the encoder, each object token is the mean of the object's encoded cells, in one frame or over every frame in which it appears, plus a learned embedding of its per-frame bounding box. It is an analogue of TrajViT's interface on a frozen encoder, not a reproduction of end-to-end TrajViT.

\paragraph{Training-free, applied to the trained full-token model at test time.}
These methods act after the vision encoder and only at inference. The model is the full-token model, trained as usual, so they save inference time but no training time. We run the authors' code (FlashVID from its own repository, VidCom2, DyCoke and HoliTom from the Qwen3-VL branch of the VidCom2 repository, VLM-Pruner's release, which handles single images, applied to each frame) and set each method's ratio so that its kept share equals \Halo's.
\emph{FlashVID} \cite{flashvid} splits the clip into segments of similar frames and keeps, within each, tokens chosen for attention and diversity.
\emph{VidCom2} \cite{vidcom2} keeps each frame's most distinctive tokens and drops those common to the whole clip.
\emph{DyCoke} \cite{dycoke} merges tokens that repeat across neighboring frames and prunes the key-value cache while decoding.
\emph{HoliTom} \cite{holitom} merges redundant tokens over time and space, before the language model and again inside it.
\emph{VLM-Pruner} \cite{vlmpruner} prunes after the first language-model layer, keeping a few pivot tokens and the tokens least similar to them and fusing the rest into them.
The \emph{\Halo's input} rows feed \Halo's tokens to the full-token model at test time (\cref{sec:supp_trainfree}).

\section{Benchmark details}
\label{sec:supp_data}

Each benchmark is described in the same order: how the scenes are made, the splits, how the questions and training answers are produced, and the metric. The two synthetic benchmarks come with the simulator's per-object masks for every frame. For Perception Test we run the Segment Anything Model (SAM)~\cite{sam2} prompted with the dataset's own box tracks (\cref{sec:supp_ptest}). Each benchmark has a training and a test split. Every run trains for a number of epochs fixed per benchmark in advance and is evaluated at its final checkpoint (\cref{sec:supp_training}), so no checkpoint is chosen on test data.

\subsection{\taskP}
\label{sec:supp_plaus}

\begin{figure*}[t]
  \centering
  \includegraphics[width=\linewidth]{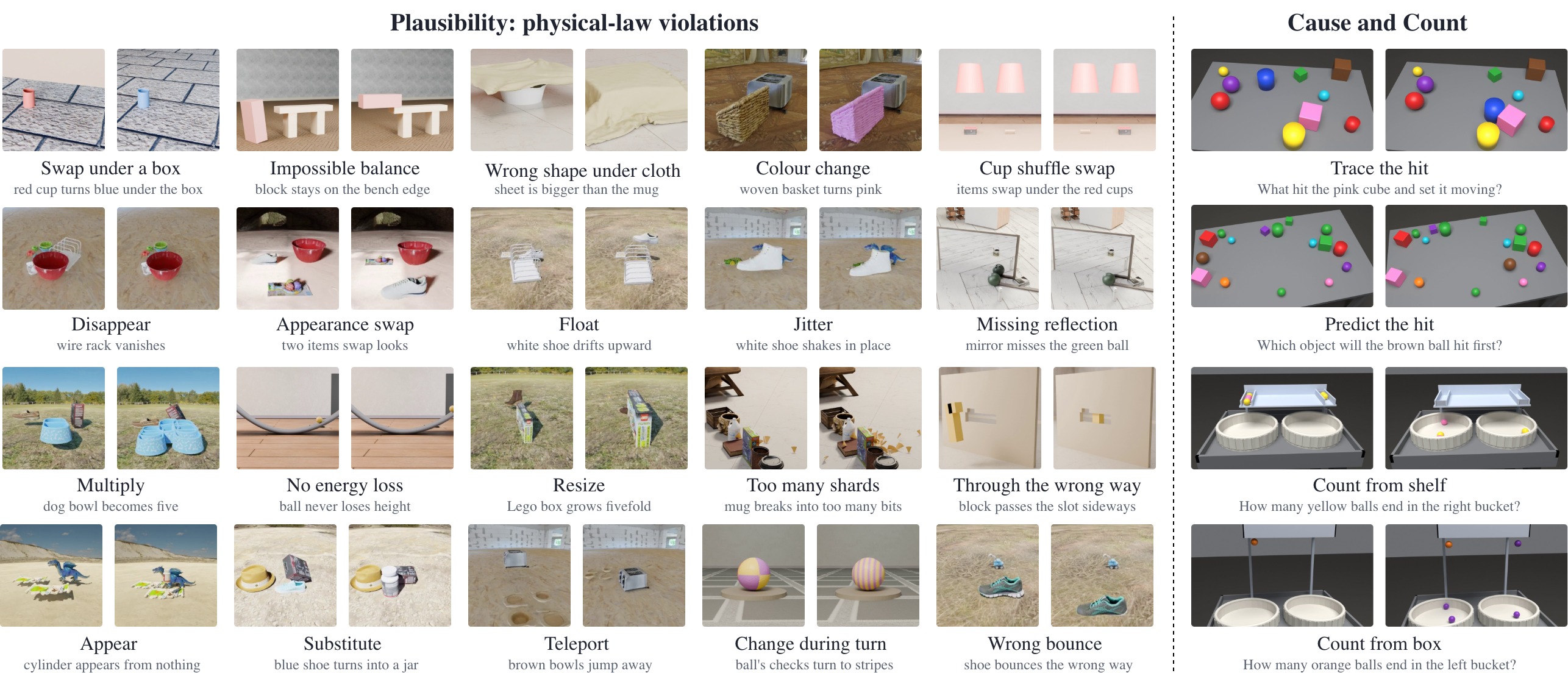}
  \caption{\textbf{Every category of the two synthetic benchmarks.} Left: the 20 \taskP categories, two frames of an implausible clip each, before and after the violation, or the plausible clip against its implausible counterpart at the same moment. Every implausible clip has a plausible counterpart with the same scene, objects and camera (\cref{tab:categories} describes each). Right: the \taskC categories. Trace the hit and Predict the hit use the same kind of collision scene, and the two counting categories differ in where the objects come from, an open shelf or a closed box.}
  \label{fig:alltasks_full}
\end{figure*}

\begin{table*}[!t]
  \centering
  \caption{\textbf{The 20 \taskP categories and what each implausible clip breaks.} Each implausible clip has a plausible counterpart with the same scene, objects and camera, in which the law is obeyed. In the built scenes the change is hidden from view where possible (under the box or cups, under the sheet, on the far side of the turntable), so it can only be detected by remembering what came before.}
  \label{tab:categories}
  \footnotesize
  \setlength{\tabcolsep}{5pt}
  \begin{tabular}{@{}l>{\raggedright\arraybackslash}p{\dimexpr\textwidth-3.7cm\relax}@{}}
    \toprule
    Category & What goes wrong in the implausible clip \\
    \midrule
    \multicolumn{2}{@{}l}{\emph{Household objects tossed or dropped onto a surface (Kubric)}} \\
    Color change & One object suddenly changes color. \\
    Resize & One object suddenly grows or shrinks, by a factor of about 0.25 to 4. \\
    Substitute & One object turns into a different object, which carries on along the same path. \\
    Disappear & One object vanishes mid-scene. \\
    Appear & A new object appears out of nowhere. \\
    Multiply & One object suddenly becomes two to five identical copies. \\
    Teleport & One object jumps to a different place without traveling in between. \\
    Float & One object starts drifting upward with nothing lifting it. \\
    Jitter & One object starts shaking violently in place with nothing pushing it. \\
    Appearance swap & Two objects swap appearances. Each keeps moving as before. \\
    Wrong bounce & After a collision, one object bounces off at a clearly wrong angle, about 120--135$^\circ$ from where it should go. \\
    \midrule
    \multicolumn{2}{@{}l}{\emph{Built scenes (Blender)}} \\
    Swap under a box & A large box is lowered over two to four objects and lifted again. When it lifts, two objects have swapped places, or one has changed size or color. \\
    Cup shuffle swap & Two or three objects are covered by identical cups, which are shuffled. At the reveal, two objects come out from under each other's cups. \\
    Wrong shape under cloth & An object stands in view and a sheet is dropped over it. The sheet settles into a clearly different, larger shape than that object. \\
    Too many shards & A falling mug, plate, bowl or vase breaks on the floor into several times as many pieces as its volume could make. \\
    No energy loss & A ball rolls back and forth in a U-shaped ramp. Instead of rising a little less on each swing, as friction makes every real ball do, it returns to the same height every time. \\
    Through the wrong way & An object flies at a wall with a slot cut to the object's own shape. Instead of turning to line up with the slot, it passes through sideways, where its shape does not match the opening. \\
    Change during turn & Objects ride on platforms that turn exactly one full circle. When an object comes back round, its color, pattern or depth has changed while it faced away. \\
    Impossible balance & A block placed overhanging the edge of a stack stays put instead of falling, or a block placed squarely on a stable stack makes the whole stack topple. \\
    Missing reflection & An object rolls or falls in front of a wall mirror, but the mirror shows no reflection of it. \\
    \bottomrule
  \end{tabular}
  
\end{table*}
\paragraph{Scenes.}
Every scene is rendered twice from the same seed, once as the simulation runs (the plausible clip) and once with a single violation applied to one object or to the scene's physics (the implausible clip), so the two clips share scene, objects, camera and lighting and differ only in the violation. \cref{tab:categories} lists the 20 categories and what each implausible clip breaks, and \cref{fig:alltasks_full} shows a clip of each. Eleven categories use Kubric \cite{kubric}: two to eight scanned household objects are dropped or tossed onto a surface under an HDRI environment, simulated in PyBullet and rendered at 256$\times$256, 60 frames at 12\,fps, with the violation injected part-way through the clip. Test scenes draw from objects and backgrounds held out of training. Nine categories are built in Blender with its rigid-body, cloth and fracture simulations, at 832$\times$480, 81 frames at 16\,fps, from a library of furniture, props, materials and HDRIs. A scenario script places the objects and the apparatus (box, cups, sheet, ramp, slot wall, turntable, bench, mirror), runs the plausible branch, then re-runs the same seed with the violation. Each generator checks its own output (the violation is visible, the objects stay in frame, the masks agree with the render) and rejects the seed otherwise. Masks come from the renderer's object indices in both pipelines, one id per object, apparatus included.

\paragraph{Splits.}
Training: 4{,}779 pairs, 240 per category (219 for cup shuffle). Test: 1{,}000 pairs, 50 per category, so 2{,}000 clips. Training and test scenes use disjoint seeds.

\paragraph{Question, training answers and metrics.}
The model is asked whether the events in the clip are physically plausible and, if not, what happened. Training answers are free text written by Gemini~3.1~Pro \cite{geminiteam2025geminifamilyhighlycapable} from four frames of the clip and the simulator's facts (plausible or not, which violation, when, and which object), four question--answer pairs per clip. The evaluation question appears word for word in about 16\% of the training questions, and its answers give the verdict and then describe the violation or the motion.
We report three numbers on the 1{,}000 test pairs: (1) \emph{plausible accuracy}, the share of plausible clips called plausible, (2) \emph{flagged}, the share of implausible clips called implausible, and (3) \emph{identified}, the share of implausible clips whose answer describes the correct violation (\cref{tab:main} calls the first and the last \emph{plausible} and \emph{implausible}). The first two must be read together, since a model that calls every clip implausible flags all of them while accepting none. Identified is the main measure. It is judged by Gemini~3.1~Pro, which reads only the model's answer and assigns the violation it describes to one of the 20 categories, or to none of them. On 100 hand-labeled answers (five per category, from three models) the judge agreed with a human annotator on all 100.

\subsection{\taskC}
\label{sec:supp_comp}
\paragraph{Scenes.}
Each scene is simulated in PyBullet and rendered in Blender at 832$\times$480, 81 frames at 16\,fps, with masks from the renderer's object indices, apparatus included. In the collision families a launcher starts a chain of hits among small blocks, balls and cylinders on a table. \emph{Predict the hit} uses the same kind of scene, and each clip ends before the hit asked about. The simulation runs on for 3\,s past the end of the clip to give the answer. In the counting families balls are pushed off a shelf, or objects fall out of a closed box, and land in one or two buckets. Every scene is generated at one of four difficulty levels, with equal numbers of scenes per level in every family. With each level the scenes gain objects, the objects get smaller and more alike, and more of them take no part in the question. At levels 1 to 4 the collision scenes hold 8 to 10, 14 to 18, 22 to 28 and 32 to 40 objects, and the counting scenes drop 3 to 8, 6 to 14, 10 to 24 and 20 to 40 of them. In the collision scenes these distractors sit closer to the chain of hits and start decoy collisions of their own, and in the counting scenes more balls drop at once in colors that are harder to tell apart. \Cref{tab:levels} gives accuracy by level.

\paragraph{Splits.}
Training: 1{,}000 scenes with 5{,}095 questions, 250 scenes per family. Test: 200 scenes with 1{,}021 questions, 50 per family. Both splits are balanced over the four levels and use disjoint seeds.

\paragraph{Question, training answers and metrics.}
Each clip comes with about five questions. In the collision scenes they ask what hit a given object, what started the chain, the chain of hits, the hitter's color, whether an object moved, how many moved, whether one would have moved without another and, in the clips cut short, what will be hit next. In the counting scenes they ask how many started on the shelf or fell from the box, how many ended in a bucket, in all or of one color or shape, and which bucket holds more. Training answers come from the simulator rather than from a captioning model. Each is a count, yes or no, a color, an object named by its color and shape or, for the chain question, one or two sentences that list the hits in order. The metric is accuracy over the test questions, overall and by question family, scored as follows.
Every question ends with a fixed answer-format line. A short answer is parsed and scored by exact match against the simulator: a count must be equal, an object is correct when it names the right color and shape (ball and sphere, block and cube are the same). A chain question (``Explain what made the blue ball move'') is correct when the answer repeats the simulator's sentence, case and punctuation aside. Any other answer, typically one that reasons before it answers, goes to a text-only judge (Gemini~3.1~Pro, temperature 0) that extracts the final answer and applies the same rules, and an answer that declines, says it cannot tell or gives several different final answers counts as wrong.

\begin{table}[h]
  \centering
  \caption{\textbf{\taskC accuracy by difficulty level.} Accuracy (\%) on the test questions of each level (about 255 per level) for the model trained and tested on each input. From level 1 to 4 the scenes gain objects, the objects shrink and look more alike, and the colors go from distinct to similar.}
  \label{tab:levels}
  \footnotesize
  \setlength{\tabcolsep}{2pt}
  \begin{tabular}{@{}ll cccc@{}}
    \toprule
    Model & Input & Level 1 & Level 2 & Level 3 & Level 4 \\
    \midrule
    \qwen & Full-token & 94.1 & 75.9 & 63.5 & 51.0 \\
    & Objects & 82.7 & 60.7 & 53.2 & 42.4 \\
    \rowcolor{oursbg}& Objects + halo (\Halo) & 92.2 & 80.5 & 67.9 & 52.5 \\
    \midrule
    \internvl & Full-token & 97.3 & 83.3 & 62.7 & 58.4 \\
    & Objects & 91.0 & 77.4 & 60.3 & 51.8 \\
    \rowcolor{oursbg}& Objects + halo (\Halo) & 97.6 & 83.3 & 63.9 & 56.0 \\
    \bottomrule
  \end{tabular}
\end{table}
\subsection{Perception Test}
\label{sec:supp_ptest}

\begin{table*}[!t]
  \centering
  \caption{\textbf{Perception Test accuracy of every input and baseline, both models} \cite{perceptiontest}: multiple-choice accuracy (\%) on 3{,}647 questions from 1{,}000 held-out real videos, by skill (physics, semantics, abstraction, memory). Chance is 33.3\%. \Halo keeps 60\% (\qwen) and 65\% (\internvl) of the tokens on these close-up tabletop clips, with objects and hands segmented by SAM \cite{sam2}. Training-free methods prune the trained full-token model to \Halo's share. \Halo's row takes its object locations from the SAM masks, and \cref{tab:maskfree} compares it with predicted object locations.}
  \label{tab:ptest}
  \footnotesize
  \setlength{\tabcolsep}{3pt}
  \begin{tabular}{@{}l r ccccc r ccccc@{}}
    \toprule
    & \multicolumn{6}{c}{\qwen} & \multicolumn{6}{c}{\internvl} \\
    \cmidrule(lr){2-7}\cmidrule(lr){8-13}
    Input & Tokens & All & Phys. & Sem. & Abstr. & Mem. & Tokens & All & Phys. & Sem. & Abstr. & Mem. \\
    \midrule
    \multicolumn{13}{@{}l}{\emph{Pretrained}} \\
    Full-token & 100\% & 73.1 & 69.1 & 86.3 & 65.8 & 63.1 & 100\% & 73.7 & 71.3 & 83.9 & 66.9 & 67.3 \\
    \midrule
    \multicolumn{13}{@{}l}{\color{trainedfg}\emph{Trained}} \\
    Full-token & 100\% & 86.2 & 86.6 & 91.5 & 81.7 & 76.2 & 100\% & 83.7 & 82.9 & 89.3 & 79.5 & 80.4 \\ %
    \rowcolor{oursbg}\Halo & 60\% & 85.9 & 85.9 & 91.8 & 78.9 & 89.3 & 65\% & 85.6 & 85.1 & 90.1 & 82.0 & 83.3 \\ %
    Coarse view only & 4\% & 75.1 & 75.8 & 83.0 & 66.3 & 71.4 & 6\% & 64.8 & 71.5 & 70.0 & 54.1 & 42.9 \\ %
    Temporal redundancy pruning & 60\% & 86.3 & 86.5 & 92.5 & 79.9 & 83.3 & 65\% & 84.2 & 84.5 & 89.4 & 78.8 & 81.0 \\ %
    AutoGaze & its own & 67.1 & 68.7 & 75.1 & 57.8 & 58.9 & its own & 70.7 & 71.7 & 80.0 & 61.2 & 58.9 \\ %
    DivPrune & 60\% & 86.5 & 86.0 & 92.5 & 81.1 & 82.7 & 65\% & 84.5 & 84.5 & 89.7 & 79.7 & 80.4 \\ %
    \midrule
    \multicolumn{13}{@{}l}{\color{freefg}\emph{Training-free pruning baselines, as in \cref{tab:main}}} \\
    FlashVID & 60\% & 85.6 & 85.4 & 91.2 & 81.2 & 76.8 & 65\% & 83.2 & 82.7 & 89.0 & 78.4 & 78.0 \\ %
    VidCom2 & 60\% & 85.7 & 85.2 & 92.2 & 81.0 & 76.2 & 65\% & 83.1 & 82.4 & 88.9 & 78.3 & 80.4 \\ %
    DyCoke & 60\% & 84.6 & 82.4 & 91.4 & 81.4 & 76.8 & 65\% & 81.5 & 76.8 & 89.2 & 79.4 & 82.1 \\ %
    VLM-Pruner & 60\% & 85.3 & 84.1 & 91.7 & 81.2 & 78.0 & 65\% & 82.7 & 81.1 & 89.2 & 78.2 & 80.4 \\ %
    HoliTom & 60\% & 78.8 & 71.2 & 89.9 & 77.7 & 73.2 & 65\% & 76.6 & 70.2 & 87.6 & 73.2 & 77.4 \\ %
    \bottomrule
  \end{tabular}
\end{table*}
\paragraph{Videos.}
Perception Test \cite{perceptiontest} releases labels for its train and validation splits only and keeps the test labels for its challenge server. We take the videos of those two splits that carry three-choice video questions in four skill areas (physics, semantics, abstraction and memory): scripted real videos, mostly of people handling objects on a table.
Each clip is reduced to 60 frames at evenly spaced source frames and re-encoded at 480\,px high with its real duration preserved, so the timestamps in the prompt stay true. Of the 6{,}215 training clips, 6{,}122 are 852$\times$480, which \qwen encodes as 27$\times$15 cells per frame. The others are 41 wide-screen clips at 1028$\times$480, which its processor feeds at 928$\times$416, 36 clips at 640$\times$480, 15 portrait clips at 272$\times$480 and one at 360$\times$480.

\paragraph{Splits.}
We re-split by video: 6{,}215 training videos with 22{,}885 questions and 1{,}000 test videos with 3{,}647, with the same mix of skill areas and question types in both.

\paragraph{Question, training answers and metrics.}
The questions are the dataset's own. The prompt lists the three options as (A), (B), (C) and asks for the letter, and the training answers are the letter followed by the option text.
The metric is accuracy of the chosen letter over the 3{,}647 test questions, overall and by skill area.

\paragraph{Masks.}
The dataset annotates objects with box tracks on sparse frames, labeled by type.
We interpolate the boxes onto our 60 frames, drop the labels that name the stage rather than an object (table, cloth, wall), and prompt SAM \cite{sam2} with the boxes.
Hands are not tracked for most videos, so we detect them with Grounding~DINO and mask them with SAM.
Any mask pixel claims its cell. Over the training set the object tokens are 44\% of \qwen's grid and \Halo keeps 63\%. Over the test set \Halo keeps 60\% of \qwen's tokens and 65\% of \internvl's, against about 40\% on the synthetic sets.

\subsection{Benchmark robustness to text-only shortcuts}
\label{sec:supp_blind}
Question-answering benchmarks can often be answered from the question alone, through answer priors and other non-visual shortcuts \cite{travl,vsibench_debiased}. To check that ours cannot, we ask every question with no frames.
On \taskC, pretrained \qwen answers 39.7\% of the questions with the video (\cref{tab:main}) but 19.5\% from the question alone. Most of that comes from the 299 yes/no questions, which are balanced, and on the other 722 questions the model without frames answers under 7\%, so the answers depend on what happens in the clip.
On Perception Test, pretrained \qwen answers 73.1\% of the questions with the video and 43.5\% without it, 10 points above chance.
On \taskP the question is the same for every clip, and each scene appears once as a plausible and once as an implausible clip, so the text alone gives no clue and a model without frames can only guess.

\section{Models and inputs}
\label{sec:supp_schemes}
\label{sec:supp_internvl}
\label{sec:supp_budget}

\paragraph{Qwen3-VL-8B} \cite{qwen3vl} encodes 16\,px patches with a 27-layer, about 400M-parameter vision transformer that attends over all patches of a frame, then merges each 2$\times$2 group of patches into one language-model token.
A token therefore covers a 32$\times$32\,px \emph{cell}. On the two synthetic benchmarks a cell is an object cell when an object covers at least 3\% of its pixels (\cref{sec:setup}). On Perception Test any SAM mask pixel claims its cell (\cref{sec:supp_ptest}). An 832$\times$480 frame becomes a 15$\times$26 grid of 390 tokens, a 256$\times$256 frame an 8$\times$8 grid.
By default the encoder also merges pairs of consecutive frames. We keep one time step per frame, giving 23{,}400 visual tokens for a 60-frame clip at 832$\times$480.
Features from three intermediate encoder layers are additionally added to the first language-model layers at the visual positions (DeepStack \cite{deepstack}), so any token we remove is removed from these paths too.
Positions use M-RoPE, Qwen's multimodal rotary embedding, which gives every visual token a time, height and width index instead of one sequence index, so removing tokens does not renumber the ones we keep.

\paragraph{InternVL3.5-8B} \cite{internvl35} pairs a 24-layer, 300M-parameter InternViT encoder with a Qwen3-8B language model.
Following its own video pipeline, each of the 60 frames is resized to one 448$\times$448 tile and cut into 14\,px patches, and each 2$\times$2 group of neighboring patch features is stacked into one vector, InternVL's pixel shuffle, so four patches make one token. A token therefore covers a 28$\times$28\,px cell and a frame gives a 16$\times$16 grid of 256 tokens. Object cells follow the same rule as for \qwen.
The encoder adds a learned absolute position embedding to every patch. We add it to every patch of the frame first and only then discard the dropped ones, so each kept patch carries the embedding of its true place.
The language model uses one-dimensional positions, and every kept token keeps the position it would have in the complete sequence, so dropped cells leave gaps instead of shifting their neighbors.
In the coarse view experiments each frame is resized to a 112$\times$112\,px square, 4$\times$4 cells of 28\,px, and encoded by the same encoder with its position embeddings interpolated, as \internvl does for any other input size.

\paragraph{Training details.}
\label{sec:supp_training}
Every input is trained from the same pretrained checkpoint with the same recipe: LoRA \cite{lora} on the language model (rank 64 on the attention and feed-forward projections of every layer, learning rate $2\times10^{-4}$, lowered on Perception Test) and the vision-to-language projector ($10^{-5}$), the vision encoder frozen, a cosine schedule and an effective batch of 32 on two H200 GPUs, for 6 epochs on \taskP, 10 on \taskC and 3 on Perception Test. The epoch count is the same for every input of a benchmark, so the schedule is never a variable in a comparison. Both models use the same recipe and training rows. \cref{tab:budget} gives the token count of every input per clip on both models and all three benchmarks. Throughout the supplement, as in the analysis (\cref{tab:ablation}), the object inputs take their object locations from the ground-truth masks. \Halo as a pruning rule takes them from its predicted object locations instead. That version appears in \cref{tab:main} and in \cref{tab:equiv}. \cref{sec:supp_predicted} compares the accuracy with ground-truth masks against the accuracy with predicted object locations (\cref{tab:maskfree}).

\begin{table}[t]
  \centering
  \caption{\textbf{How many visual tokens each input keeps per clip.} \taskCs: \taskC. Means over the test clips, counted with each model's own object masks on its own grid. \qwen's \taskP mean mixes 256$\times$256 Kubric clips with 832$\times$480 Blender clips, and \internvl squashes every frame to 448$\times$448. Temporal redundancy pruning and DivPrune are set to match \Halo's count, and AutoGaze picks its own. The vision encoder processes every patch for the full-token and one-token-per-object inputs, and only the kept patches for every other input.}
  
\label{tab:budget}
  \scriptsize
  \setlength{\tabcolsep}{2pt}
  \resizebox{\linewidth}{!}{%
  \begin{tabular}{@{}>{\raggedright\arraybackslash}p{3.4cm} rr rr rr@{}}
    \toprule
    & \multicolumn{6}{c}{Mean over the test clips} \\
    \cmidrule(lr){2-7}
    & \multicolumn{2}{c}{\taskP} & \multicolumn{2}{c}{\taskCs} & \multicolumn{2}{c}{Percept.\ Test} \\
    \cmidrule(lr){2-3}\cmidrule(lr){4-5}\cmidrule(lr){6-7}
    Scheme & Qwen3-VL & InternVL & Qwen3-VL & InternVL & Qwen3-VL & InternVL \\
    \midrule
    \arrayrulecolor{tabline}
    Full-token & 12{,}642 & 15{,}360 & 23{,}400 & 15{,}360 & 24{,}180 & 15{,}360 \\
    \specialrule{0.3pt}{1pt}{1pt}
    Coarse view & 960 & 960 & 960 & 960 & 960 & 960 \\
    \specialrule{0.3pt}{1pt}{1pt}
    Random + coarse view & 3{,}742 & 3{,}451 & 5{,}623 & 4{,}349 & 11{,}472 & 8{,}080 \\
    \specialrule{0.3pt}{1pt}{1pt}
    Objects & 2{,}782 & 2{,}491 & 4{,}663 & 3{,}389 & 10{,}512 & 7{,}120 \\
    \specialrule{0.3pt}{1pt}{1pt}
    One token per object & 181 & 184 & 716 & 688 & 701 & 701 \\
    \specialrule{0.3pt}{1pt}{1pt}
    One token per object per clip & 4 & 3 & 19 & 19 & 15 & 15 \\ %
    \specialrule{0.3pt}{1pt}{1pt}
    Objects + coarse view & 3{,}742 & 3{,}451 & 5{,}623 & 4{,}349 & 11{,}472 & 8{,}080 \\
    \specialrule{0.3pt}{1pt}{1pt}
    \rowcolor{oursbg}Objects + halo (\Halo) & 4{,}840 & 4{,}628 & 9{,}727 & 7{,}342 & 14{,}398 & 10{,}004 \\
    \specialrule{0.3pt}{1pt}{1pt}
    AutoGaze & 471 & 609 & 133 & 133 & 1{,}590 & 1{,}590 \\ %
    \arrayrulecolor{black}
    \bottomrule
  \end{tabular}}
  
\end{table}

\section{Extended results and breakdowns}
\label{sec:supp_stats}

In addition to \cref{tab:ablation,tab:main} of the main paper, this section gives confidence intervals for \Halo against the full-token model (\cref{tab:equiv}), the plausible-accepted and flagged measures of the inputs and baselines on \taskP (\cref{tab:plaus_full}), \taskC accuracy by question family (\cref{tab:comp_full}), and \taskP violations identified per category (\cref{tab:supp_percat_named}). Accuracy by difficulty level is in \cref{tab:levels} of \cref{sec:supp_comp}, and every input and baseline on Perception Test, by skill area, is in \cref{tab:ptest} of \cref{sec:supp_ptest}.
All comparisons are paired exact McNemar tests \cite{mcnemar} on the same clips (\taskP, 1{,}000 pairs) or questions (\taskC, 1{,}021, Perception Test, 3{,}647). The intervals of \cref{tab:equiv} come from a bootstrap that resamples whole videos, since questions of one video are not independent. They differ from question-level intervals by at most half a point. For \Halo against the full-token model the two analyses agree: only \internvl's Perception Test difference excludes zero in \cref{tab:equiv}, and it is also the only significant McNemar test.

\paragraph{\taskP, all three measures (\cref{tab:plaus_full}).}
The \emph{called plausible} and \emph{flagged} columns show how each input reaches its identified score. The full-token model and \Halo accept at least 96\% of the plausible clips and flag 82 to 91\% of the implausible ones on both models. Several baselines trade one for the other. On \qwen, HoliTom flags 87.7\% of the implausible clips but accepts only 38.7\% of the plausible ones, and VLM-Pruner accepts 65.8\%. On \internvl, one token per object per clip accepts every plausible clip and flags none, and the coarse view alone flags half of the implausible clips (49.8\%).

\paragraph{\taskC by question family and difficulty level (\cref{tab:comp_full,tab:levels}).}
The counting families are the hardest for every input, under 61\% for all of them, against 81 to 90\% on the two collision families for the full-token model and \Halo. Objects alone lose most on the counting questions, 8 to 15 points on both models. On the collision families the loss is about 11 points on \qwen and under 2 on \internvl. By difficulty level (\cref{tab:levels}), the full-token model falls from 94.1 to 51.0\% on \qwen and from 97.3 to 58.4\% on \internvl from level 1 to 4. \Halo stays within 5 points of it at every level, above it at levels 2 and 3 on \qwen. Objects alone trail at every level, 9 to 15 points on \qwen and 2 to 7 on \internvl.

\paragraph{Perception Test by skill area (\cref{tab:ptest}).}
It is the real-video counterpart of \cref{tab:plaus_full,tab:comp_full} and adds the per-skill breakdown that \cref{tab:main} has no room for. \Halo keeps 60 to 65\% of the tokens. It is within 0.3 points of the full-token model on \qwen and 1.9 points above it on \internvl. The two trained baselines at the same share, temporal redundancy pruning and DivPrune, land in the same range. The coarse view and AutoGaze lose 11 to 19 points. Among the training-free methods only HoliTom falls clearly behind, by about 7 points. By skill, \Halo's gain on \qwen comes from the memory questions (89.3 against 76.2) and its loss from abstraction (78.9 against 81.7).

\paragraph{\taskP results per category.}
\label{sec:supp_percat}
\cref{tab:supp_percat_named} breaks \taskP down by category. With 50 clips per \taskP category (48 for wrong shape under cloth), one clip is 2 points, so differences under about 15 points within a category are not reliable on their own.
With objects alone, \qwen still flags 88.8\% of the implausible clips, close to the full-token model's 91.0\%, but identifies the violation in 81.9\% against 86.3\%, so it more often flags a clip for the wrong reason (6.9\% of the clips against 4.7\%). The gap is largest for wrong bounces (96\% flagged and 62\% identified, against 100\% and 86\%) and teleports (94\% and 84\%, against 98\% and 96\%). \internvl with objects alone also flags fewer violations (67.9\% against 82.3\%).

\begin{table}[t]
  \centering
  \caption{\textbf{\Halo with predicted object tokens against the full-token model: paired difference and confidence interval.} Accuracy (\%) and the paired difference, \Halo minus full-token, with a 95\% interval from a bootstrap that resamples whole videos (pairs on \taskP, scenes on \taskC, videos on Perception Test, 10{,}000 draws), since questions of one video are not independent. Every interval has a lower bound above $-4$ points, and on \internvl's Perception Test \Halo is more accurate. The intervals cover the sampling of test items. Each configuration is trained once.}
  \footnotesize
  \setlength{\tabcolsep}{3pt}
  \begin{adjustbox}{max width=\linewidth}%
  \begin{tabular}{@{}ll ccc c@{}}
    \toprule
    Benchmark & Model & \Halo & Full & Difference & 95\% CI \\
    \midrule
    \arrayrulecolor{tabline}
    \taskPs, implausible & Qwen3-VL & 84.8 & 86.3 & $-1.5$ & $[-3.9, +0.8]$ \\
                         & InternVL & 78.3 & 79.4 & $-1.1$ & $[-3.3, +1.1]$ \\
    \specialrule{0.3pt}{1pt}{1pt}
    \taskPs, plausible & Qwen3-VL & 95.7 & 96.8 & $-1.1$ & $[-2.5, +0.3]$ \\
                       & InternVL & 98.9 & 99.5 & $-0.6$ & $[-1.3, +0.1]$ \\
    \specialrule{0.3pt}{1pt}{1pt}
    \taskCs & Qwen3-VL & 73.6 & 71.1 & $+2.5$ & $[-0.4, +5.4]$ \\
            & InternVL & 74.8 & 75.4 & $-0.6$ & $[-2.9, +1.7]$ \\
    \specialrule{0.3pt}{1pt}{1pt}
    Perception Test & Qwen3-VL & 85.8 & 86.2 & $-0.4$ & $[-1.6, +0.7]$ \\
                    & InternVL & 85.4 & 83.7 & $+1.7$ & $[+0.6, +2.8]$ \\
    \arrayrulecolor{black}
    \bottomrule
  \end{tabular}%
  \end{adjustbox}
  \label{tab:equiv}
\end{table}
\begin{table*}[!t]
  \centering
  \caption{\textbf{\taskP: inputs and baselines on all three measures, both models} for \qwen and \internvl on 1{,}000 test pairs (\%), every scheme trained and tested with the same input. \emph{Called plausible}: plausible clips accepted. \emph{Flagged}: implausible clips rejected. \emph{Violation identified}: implausible clips whose answer also names the correct violation. Schemes are defined in \cref{sec:schemes}. Pretrained models get a one-line setup description before the question. \Halo's row is shaded. Per-category results are in \cref{tab:supp_percat_named}. Among the trained inputs, one token per object and DivPrune act after the vision encoder, which then still sees every patch, and every other one removes patches before it. The training-free baselines act after the encoder or inside the language model (\cref{sec:supp_related}). \Halo's row takes its object locations from the ground-truth masks, and \cref{tab:maskfree} compares it with predicted object locations.}
  \label{tab:plaus_full}
  \footnotesize
  \setlength{\tabcolsep}{14pt}
  \begin{tabular}{@{}>{\columncolor{white}[0pt][\tabcolsep]}l ccc cc>{\columncolor{white}[\tabcolsep][0pt]}c@{}}
    \toprule
    & \multicolumn{3}{c}{\qwen} & \multicolumn{3}{c}{\internvl} \\
    \cmidrule(lr){2-4}\cmidrule(lr){5-7}
    & Plausible & \multicolumn{2}{c}{Implausible} & Plausible & \multicolumn{2}{c}{Implausible} \\
    \cmidrule(lr){2-2}\cmidrule(lr){3-4}\cmidrule(lr){5-5}\cmidrule(lr){6-7}
    Input & \hd{called\\plausible} & \hd{implausibility\\flagged} & \hd{violation\\identified} & \hd{called\\plausible} & \hd{implausibility\\flagged} & \hd{violation\\identified} \\
    \midrule
    \multicolumn{7}{@{}l}{\emph{Pretrained, full video, with the setup description before the question}} \\
    Pretrained & 99.5 & 1.4 & 0.9 & 96.7 & 2.8 & 0.4 \\ %
    \midrule
    \multicolumn{7}{@{}l}{\color{trainedfg}\emph{Trained, every token kept}} \\
    full-token & 96.8 & 91.0 & 86.3 & 99.5 & 82.3 & 79.4 \\ %
    \midrule
    \multicolumn{7}{@{}l}{\color{trainedfg}\emph{Trained on a subset of the tokens, the inputs of \cref{tab:ablation}}} \\
    coarse view only & 93.2 & 85.5 & 79.4 & 99.6 & 49.8 & 43.5 \\
    objects & 96.9 & 88.8 & 81.9 & 99.6 & 67.9 & 64.8 \\
    one token per object per frame & 96.0 & 81.5 & 75.4 & 99.6 & 61.1 & 58.1 \\ %
    one token per object per clip & 72.3 & 74.6 & 54.7 & 100.0 & 0.0 & 0.0 \\ %
    objects + coarse view & 95.4 & 93.0 & 88.9 & 99.9 & 61.7 & 58.9 \\ %
    \rowcolor{oursbg}objects + halo (\Halo) & 96.3 & 89.4 & 85.2 & 99.3 & 82.6 & 79.7 \\ %
    \midrule
    \multicolumn{7}{@{}l}{\color{trainedfg}\emph{Trained token pruning baselines, as in \cref{tab:main}}} \\
    temporal redundancy pruning & 96.1 & 87.5 & 83.4 & 99.5 & 74.8 & 71.4 \\ %
    AutoGaze & 72.8 & 81.8 & 64.8 & 99.5 & 48.7 & 43.8 \\
    DivPrune & 93.4 & 91.0 & 86.5 & 99.9 & 70.6 & 66.7 \\ %
    \midrule
    \multicolumn{7}{@{}l}{\color{freefg}\emph{Training-free pruning baselines, as in \cref{tab:main}}} \\
    \Halo's input & 94.4 & 92.3 & 85.1 & 98.3 & 77.2 & 72.8 \\
    FlashVID & 93.7 & 88.2 & 80.3 & 95.9 & 75.1 & 66.8 \\
    VidCom2 & 85.9 & 90.0 & 79.7 & 99.1 & 77.1 & 72.4 \\
    DyCoke & 78.1 & 91.1 & 78.0 & 86.8 & 75.9 & 61.0 \\
    VLM-Pruner & 65.8 & 89.7 & 73.8 & 94.6 & 78.7 & 72.2 \\ %
    HoliTom & 38.7 & 87.7 & 61.2 & 70.3 & 70.7 & 44.2 \\ %
    \bottomrule
  \end{tabular}

\end{table*}
\begin{table*}[!t]
  \centering
  \caption{\textbf{\taskC: inputs and baselines by question family, both models} for \qwen and \internvl: accuracy (\%) on the 1{,}021 test questions, by category and overall. Answers are scored against the simulator. A color and shape suffice to name an object (\cref{sec:supp_comp}). Schemes as in \cref{tab:plaus_full}. Among the trained inputs, one token per object and DivPrune act after the vision encoder, which then still sees every patch, and every other one removes patches before it. The training-free baselines act after the encoder or inside the language model (\cref{sec:supp_related}). \Halo's row takes its object locations from the ground-truth masks, and \cref{tab:maskfree} compares it with predicted object locations.}
  \label{tab:comp_full}
  \footnotesize
  \setlength{\tabcolsep}{9pt}
  \begin{tabular}{@{}>{\columncolor{white}[0pt][\tabcolsep]}l ccccc cccc>{\columncolor{white}[\tabcolsep][0pt]}c@{}}
    \toprule
    & \multicolumn{5}{c}{\qwen} & \multicolumn{5}{c}{\internvl} \\
    \cmidrule(lr){2-6}\cmidrule(lr){7-11}
    Input & \hd{Trace\\hit} & \hd{Predict\\hit} & \hd{Count\\shelf} & \hd{Count\\box} & All & \hd{Trace\\hit} & \hd{Predict\\hit} & \hd{Count\\shelf} & \hd{Count\\box} & All \\
    \midrule
    \multicolumn{11}{@{}l}{\emph{Pretrained}} \\
    Pretrained, full video & 62.4 & 32.7 & 17.3 & 21.6 & 39.7 & 53.3 & 28.7 & 14.9 & 12.3 & 32.6 \\ %
    \midrule
    \multicolumn{11}{@{}l}{\color{trainedfg}\emph{Trained, every token kept}} \\
    full-token & 87.3 & 83.3 & 52.5 & 49.6 & 71.1 & 88.7 & 84.7 & 60.4 & 58.1 & 75.4 \\ %
    \midrule
    \multicolumn{11}{@{}l}{\color{trainedfg}\emph{Trained on a subset of the tokens, the inputs of \cref{tab:ablation}}} \\
    coarse view only & 56.6 & 62.7 & 34.2 & 37.7 & 48.7 & 49.4 & 54.7 & 31.7 & 32.2 & 42.7 \\ %
    objects & 76.2 & 72.7 & 38.6 & 39.4 & 59.7 & 87.5 & 84.7 & 45.0 & 50.4 & 70.1 \\
    one token per object per frame & 24.7 & 34.0 & 17.3 & 14.8 & 22.3 & 85.7 & 82.7 & 42.6 & 48.7 & 68.2 \\ %
    one token per object per clip & 68.6 & 67.3 & 44.6 & 40.7 & 57.2 & 55.0 & 60.7 & 57.9 & 52.1 & 55.7 \\ %
    objects + coarse view & 79.0 & 77.3 & 41.6 & 44.1 & 63.3 & 86.6 & 86.0 & 48.5 & 50.4 & 70.6 \\ %
    \rowcolor{oursbg}objects + halo (\Halo) & 88.7 & 80.7 & 57.4 & 53.8 & 73.3 & 90.3 & 86.7 & 58.4 & 54.7 & 75.2 \\ %
    \midrule
    \multicolumn{11}{@{}l}{\color{trainedfg}\emph{Trained token pruning baselines, as in \cref{tab:main}}} \\
    temporal redundancy pruning & 88.5 & 83.3 & 46.5 & 46.6 & 69.7 & 89.8 & 85.3 & 54.5 & 54.2 & 73.9 \\ %
    AutoGaze & 40.6 & 46.7 & 25.2 & 24.2 & 34.7 & 58.0 & 54.7 & 29.7 & 28.0 & 45.0 \\ %
    DivPrune & 87.1 & 83.3 & 49.5 & 41.1 & 68.5 & 85.7 & 81.3 & 45.5 & 48.3 & 68.5 \\ %
    \midrule
    \multicolumn{11}{@{}l}{\color{freefg}\emph{Training-free pruning baselines, as in \cref{tab:main}}} \\
    \Halo's input & 86.8 & 80.0 & 50.5 & 51.3 & 70.4 & 88.7 & 85.3 & 48.0 & 46.6 & 70.4 \\ %
    FlashVID & 86.8 & 81.3 & 52.0 & 46.2 & 69.7 & 77.1 & 77.3 & 55.4 & 55.5 & 67.9 \\
    VidCom2 & 85.0 & 76.7 & 52.0 & 49.2 & 69.0 & 88.0 & 78.7 & 53.0 & 56.4 & 72.4 \\
    DyCoke & 87.8 & 83.3 & 52.5 & 49.6 & 71.3 & 86.6 & 84.0 & 48.5 & 53.8 & 71.1 \\
    VLM-Pruner & 83.8 & 74.7 & 49.0 & 47.5 & 67.2 & 80.6 & 80.7 & 54.5 & 55.5 & 69.6 \\
    HoliTom & 79.2 & 55.3 & 45.0 & 35.6 & 58.9 & 79.9 & 77.3 & 25.2 & 25.4 & 56.1 \\ %
    \bottomrule
  \end{tabular}

\end{table*}
\begin{table}[!t]
  \centering
  \caption{\textbf{\taskP violations identified (\%) per category} for the full-token model, \Halo and objects only (\cref{tab:ablation}). The last rows give, over the same pairs, the shares identified, flagged (implausible clips called implausible) and called plausible (plausible clips accepted). Wrong shape under cloth is scored over 48 pairs.}
  \label{tab:supp_percat_named}
  \scriptsize
  \setlength{\tabcolsep}{5pt}
  \resizebox{\linewidth}{!}{%
  \begin{tabular}{@{}l ccc ccc@{}}
    \toprule
    & \multicolumn{3}{c}{\qwen} & \multicolumn{3}{c}{\internvl} \\
    \cmidrule(lr){2-4}\cmidrule(lr){5-7}
     & \rotatebox{90}{Full-token} & \rotatebox{90}{Objects + halo} & \rotatebox{90}{Objects} & \rotatebox{90}{Full-token} & \rotatebox{90}{Objects + halo} & \rotatebox{90}{Objects} \\
    \midrule
    Color change & 84 & 78 & 66 & 76 & 76 & 68 \\
    \rowcolor{tabshade}Resize & 86 & 86 & 70 & 76 & 80 & 58 \\
    Substitute & 74 & 82 & 64 & 76 & 74 & 62 \\
    \rowcolor{tabshade}Disappear & 90 & 84 & 72 & 84 & 84 & 52 \\
    Appear & 94 & 98 & 82 & 94 & 92 & 88 \\
    \rowcolor{tabshade}Multiply & 88 & 82 & 84 & 84 & 86 & 76 \\
    Teleport & 96 & 90 & 84 & 100 & 98 & 78 \\
    \rowcolor{tabshade}Float & 98 & 100 & 96 & 100 & 100 & 90 \\
    Jitter & 74 & 50 & 66 & 72 & 82 & 70 \\
    \rowcolor{tabshade}Appearance swap & 64 & 56 & 70 & 90 & 76 & 48 \\
    Wrong bounce & 86 & 84 & 62 & 88 & 84 & 58 \\
    \rowcolor{tabshade}Swap under a box & 100 & 80 & 100 & 94 & 98 & 88 \\
    Cup shuffle swap & 66 & 98 & 82 & 2 & 8 & 0 \\
    \rowcolor{tabshade}Wrong shape under cloth & 90 & 96 & 83 & 85 & 83 & 73 \\
    Too many shards & 76 & 92 & 94 & 78 & 76 & 72 \\
    \rowcolor{tabshade}No energy loss & 100 & 100 & 100 & 86 & 92 & 76 \\
    Through the wrong way & 98 & 92 & 98 & 98 & 92 & 88 \\
    \rowcolor{tabshade}Change during turn & 72 & 62 & 72 & 52 & 52 & 34 \\
    Impossible balance & 100 & 98 & 100 & 98 & 96 & 94 \\
    \rowcolor{tabshade}Missing reflection & 90 & 96 & 92 & 54 & 64 & 24 \\
    \midrule
    Identified, all & 86.3 & 85.2 & 81.9 & 79.4 & 79.7 & 64.8 \\
    Flagged, all & 91.0 & 89.4 & 88.8 & 82.3 & 82.6 & 67.9 \\
    Plausible, all & 96.8 & 96.3 & 96.9 & 99.5 & 99.3 & 99.6 \\
    \bottomrule
  \end{tabular}}
\end{table}

\section{Further experiments with \Halo}
\label{sec:supp_maskfree}

This section has two parts. \cref{sec:supp_predicted} covers \Halo with object locations predicted by the learned head, as in \cref{sec:head}: how the head is built, what predicted object locations cost in accuracy, what the budget cap does, and how mask errors propagate. \cref{sec:supp_trainfree} asks whether \Halo needs to be trained at all, by giving its tokens to the full-token model at test time.

\subsection{\Halo with predicted object tokens}
\label{sec:supp_predicted}

\paragraph{Predicting the object locations.}
At test time \Halo's object locations come from a learned head, and the masks' counts are used only to cap the budget for the matched comparison (\cref{sec:head}).
The head does not look at the full-resolution frames the model receives. It runs the frozen \qwen vision encoder once per video on a shrunken copy of each frame, resized so that its shorter side is 256\,px, and takes the features of the encoder's 16th block, one per 2$\times$2 patch group. On an 832$\times$480 frame this gives an 8$\times$13 map, each cell standing for about 60$\times$60\,px of the full-size frame.
A small MLP maps each feature to one score and is trained with a binary target, whether any object pixel falls in the cell. Its training data are the videos and masks of the training splits of our three benchmarks (the Kubric \taskP scenes, \taskC, and Perception Test with its SAM masks), plus two public real-video segmentation datasets, UVO \cite{uvo} and VIPSeg \cite{vipseg}, added to improve its predictions on real video. It never sees a test clip.
The score map is resampled by area averaging to each model's token grid (15$\times$26 for \qwen on 832$\times$480, 16$\times$16 for \internvl), a token with a score above zero is an object token, and the halo is added as in training.

\paragraph{\Halo's accuracy with ground-truth masks against predicted object locations.}
The analysis of \cref{sec:analysis} and the training of \Halo use the simulator's masks. For \Halo to be usable, the head's predicted locations must give the same accuracy as the masks, and this comparison asks whether they do. With predicted object locations, \Halo shows no significant difference from its mask version on any of the eight measures of \cref{tab:maskfree}. %
\paragraph{Predicted tokens at a matched budget.}
Without a budget the head keeps on average 1.2 times as many tokens as the masks on \taskP and Perception Test and 1.3 times on \taskC. To compare at the masks' budget we cap each frame at the number of tokens the masks would keep, dropping the lowest scores first, halo tokens before object tokens, so the cap decides how many tokens a frame keeps and never which. The cap costs nothing in accuracy: without it, \Halo changes by at most 0.5 points on any benchmark and model (\cref{tab:maskfree}, last two rows), and no difference is significant. It only decides the budget. Measured on one A6000 over 100 \taskP clips, model loading included, the full-token model takes 7.3\,s per clip, \Halo with the capped budget 4.5\,s (38\% of the tokens kept) and \Halo uncapped 4.8\,s (44\%). %

\begin{table}[!t]
  \centering
  \caption{\textbf{\Halo with ground-truth masks against predicted object locations.} At test time \Halo can take its object locations from the ground-truth masks or from the object locations predicted by its learned head (\cref{sec:head}). Predicted locations keep somewhat more tokens than the ground truth, so we also cap them at the ground-truth count per frame. Accuracy (\%) on \taskP plausible clips accepted (Pl.) and implausible clips with the violation identified (Impl.), on the 1{,}021 \taskC questions and on the 3{,}647 Perception Test questions (PT), with the full-token model for reference.}
  \label{tab:maskfree}
  \footnotesize
  \setlength{\tabcolsep}{3pt}
  \begin{adjustbox}{max width=\linewidth}%
  \begin{tabular}{@{}l cccc cccc@{}}
    \toprule
    & \multicolumn{4}{c}{\qwen} & \multicolumn{4}{c}{\internvl} \\
    \cmidrule(lr){2-5}\cmidrule(lr){6-9}
    & Pl. & Impl. & \taskCs & PT & Pl. & Impl. & \taskCs & PT \\
    \midrule
    Full-token model & 96.8 & 86.3 & 71.1 & 86.2 & 99.5 & 79.4 & 75.4 & 83.7 \\
    \Halo, ground-truth masks & 96.3 & 85.2 & 73.3 & 85.9 & 99.3 & 79.7 & 75.2 & 85.6 \\
    \Halo, predicted object locations, capped & 95.7 & 84.8 & 73.6 & 85.8 & 98.9 & 78.3 & 74.8 & 85.4 \\ %
    \Halo, predicted object locations & 95.7 & 84.3 & 73.8 & 85.7 & 99.1 & 78.5 & 75.0 & 85.5 \\ %
    \bottomrule
  \end{tabular}%
  \end{adjustbox}
\end{table}

\paragraph{Sensitivity to mask prediction errors.}
\label{sec:supp_robust}
We test how much errors in the masks cost \Halo on two of the three benchmarks, Perception Test and \taskC. We keep the trained model and give it masks with errors added at test time, in every frame of every clip: every mask shifted by one or two cells (32 or 64\,px) in a random direction, the masks of a random quarter of the objects removed, each whole, or the masks of the small objects removed, which a predictor is most likely to miss. On Perception Test the small objects are those covering under 1\% of the frame. On \taskC, where almost every object is that small (1 to 3\,cm blocks and balls), we remove the smallest quarter of each scene's objects instead. On Perception Test accuracy falls by at most one point (\cref{tab:robust}): 0.3 points for the shifts, 0.7 for the random removal and 1.0 for the small objects, the only significant difference ($p<0.01$). The removals do take tokens away (the random quarter removes about a fifth of \Halo's tokens), but a clip has about 14 objects and a question asks about one or a few, so most questions do not involve a removed object, and the rest of the scene is still there for those that do. Small objects cost more per token lost because the small hand-held items are often what a question is about. On \taskC, whose objects are small and named by the questions, \Halo holds up as well: a one-cell shift costs nothing, and even a two-cell shift or the loss of a quarter of the objects, random or the smallest, costs only about two points, mostly on the counting questions. %
\begin{table}[t]
  \centering
  \caption{\textbf{Sensitivity to mask prediction errors} (\qwen, accuracy in \%). The \Halo model trained with the SAM masks (Perception Test) or the simulator's masks (\taskCs) is given shifted or incomplete masks at test time and picks its tokens from them. One token is one 32$\times$32\,px cell. Every mask of every clip is shifted in its own random direction, the same in all frames, and a removed mask is removed from every frame of its clip. On Perception Test the small objects are those covering under 1\% of the frame, 36\% of the masks but 8.5\% of their area (in the one video whose objects are all that small, the largest is kept). On \taskCs, where 80 to 90\% of the objects are that small, the small objects are instead the smallest quarter of each scene's objects (5\% of the object area, against 25\% for the random quarter).}
  
\label{tab:robust}
  \footnotesize
  \setlength{\tabcolsep}{3pt}
  \begin{tabular}{@{}l cc@{}}
    \toprule
    Masks at test time & Percept.\ Test & \taskCs \\
    \midrule
    No added error & 85.9 & 73.3 \\
    Every mask shifted by 1 cell & 85.6 & 74.4 \\ %
    Every mask shifted by 2 cells & 85.7 & 71.6 \\ %
    Random quarter of the objects' masks removed & 85.2 & 71.3 \\ %
    Small objects' masks removed & 84.9 & 71.4 \\ %
    \bottomrule
  \end{tabular}
\end{table}

\subsection{Can \Halo be training-free?}
\label{sec:supp_trainfree}
The full-token model, trained on every token, is given only the object and halo tokens at test time, with no retraining. We run this on the four synthetic settings, both models on \taskP and \taskC, with the tokens selected from the ground-truth masks. That is the \emph{\Halo's input} row of \cref{tab:plaus_full,tab:comp_full}, listed with the training-free methods of \cref{sec:supp_related} because it changes nothing about training. On \qwen's \taskP it identifies 85.1\% of the violations against 85.2\% for the trained \Halo. In the other three settings it trails the trained model by 3 to 7 points: 72.8 against 79.7 on \internvl's \taskP, and 70.4 against 73.3 (\qwen) and 75.2 (\internvl) on \taskC. So \Halo is not a training-free method: the model must be trained on its input.

\section{Analysis of the halo's role: details, further results and statistical tests}
\label{sec:supp_analysis}
\label{sec:leak}
\label{sec:supp_hiding}

\begin{figure*}[!t]
  \centering
  \includegraphics[width=\linewidth]{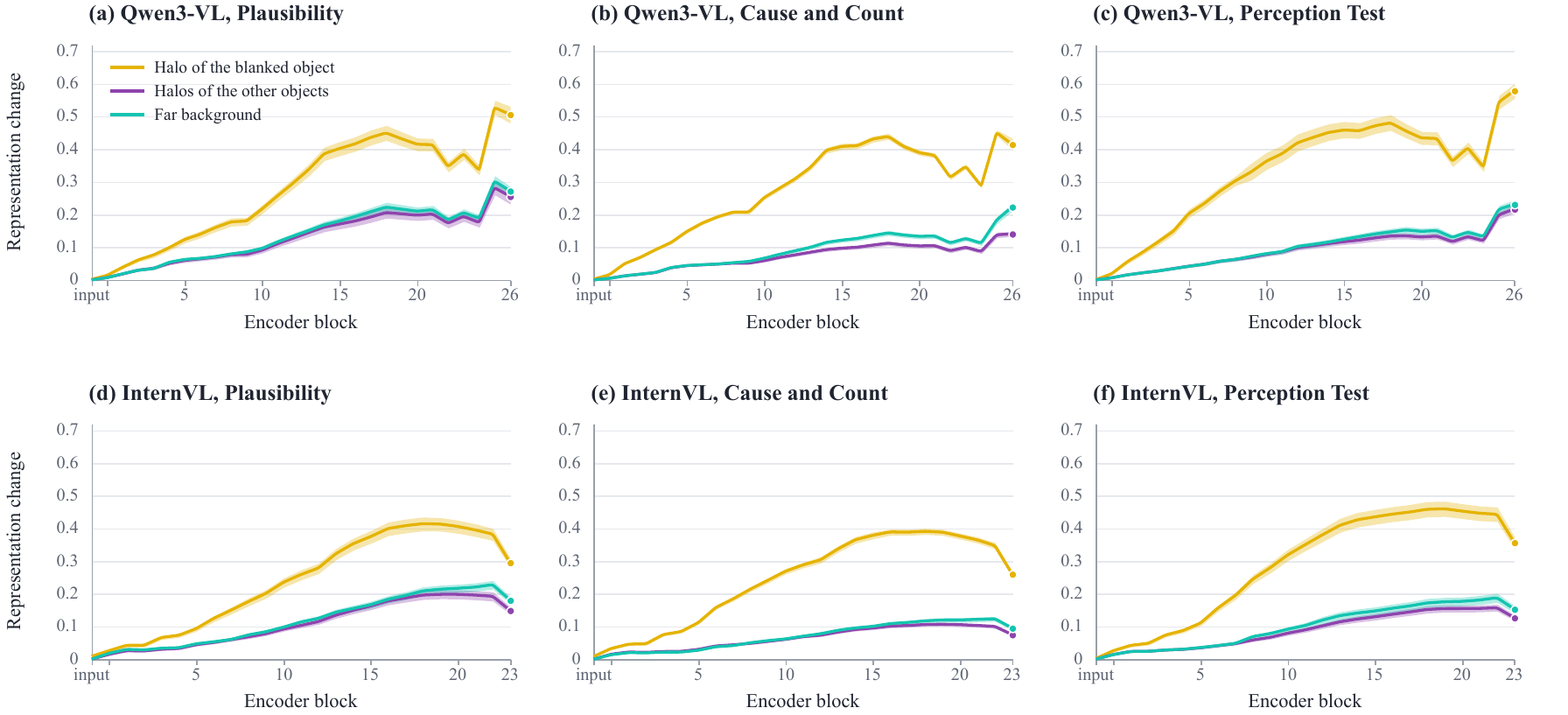}
  \caption{\textbf{The encoder trace of \cref{fig:trace} on each benchmark separately}, including the real videos of Perception Test. Same measure, groups and bands as \cref{fig:trace}, which pools all three benchmarks. One panel per model and benchmark, with the 100 clips of that benchmark.}
  \label{fig:trace_bench}
\end{figure*}

The analysis in \cref{sec:analysis} asks where the information about an object sits among the visual tokens and how it gets there. This section gives the details of the four tests behind that analysis and the results the main paper has no room for. The hiding tests (\cref{tab:leak,tab:leak_comp}) hide tokens from the trained full-token model at test time, to find which tokens the language model can read object information from. The swap test exchanges the encoder's position signals between halo cells and far cells, leaving the pixels in place, to separate the effect of position from that of the pixel values. The trace follows one object through the frozen encoder, with no language model, to tell whether a halo holds information about its own object only. The attention block cuts chosen attention links inside the encoder, to find by which route the halo receives the objects' information. For each test the section states how it is run and the statistical test behind every comparison, and it adds the hiding tests on \taskC (\cref{tab:leak_comp}), the per-benchmark encoder traces (\cref{fig:trace_bench}) and the attention-block conditions in full (\cref{tab:attnblock}). A direct measurement of where the encoder's attention goes appears only here.

\begin{table*}[!t]
  \centering
  \caption{\textbf{Hiding tokens from the language model at test time} (\taskP, 1{,}000 pairs, every value a percentage of the pairs). Each row shows the language model only the listed tokens of the trained full-token model, either with the encoder seeing the whole frame or with the hidden tokens blanked before the encoder, so that nothing visible could have attended to them. The drop between the two is what the encoder had placed in the shown tokens. \emph{Tokens seen}: share of the visual tokens (\qwen). \emph{Halo}: the tokens next to an object token. \emph{Far background}: two or more steps from any object. \emph{Accepted and identified}: pairs in which the plausible clip is accepted and the violation in its implausible twin identified. Full-token hides nothing, so its blanked column repeats the whole-frame run. In the swap rows, halo and far-background tokens exchange encoder positions with pixels unchanged, which is the point of the test, so they have no blanked variant.}
  \label{tab:leak}
  \footnotesize
  \setlength{\tabcolsep}{4pt}
  \begin{tabular}{@{}l r cccc c cc@{}}
    \toprule
    & & \multicolumn{5}{c}{\qwen} & \multicolumn{2}{c}{\internvl} \\
    \cmidrule(lr){3-7}\cmidrule(lr){8-9}
    & & \multicolumn{4}{c}{Encoder sees the whole frame} & \hd{Hidden tokens\\blanked} & \hd{Whole\\frame} & \hd{Blanked} \\
    \cmidrule(lr){3-6}\cmidrule(lr){7-7}\cmidrule(lr){8-9}
    Tokens the language model sees & \hd{Tokens\\seen (\%)} & \hd{called\\plausible} & flagged & \hd{violation\\identified} & \hd{accepted and\\identified} & \hd{violation\\identified} & \multicolumn{2}{c}{violation identified} \\
    \midrule
    \multicolumn{9}{@{}l}{\color{trainedfg}\emph{Background, at increasing distance from the objects}} \\
    Full-token & 100 & 96.8 & 91.0 & 86.3 & 83.7 & 86.3 & 79.4 & 79.4 \\
    All background (halo + far) & 78 & 89.5 & 74.1 & 62.1 & 54.5 & 6.8 & 28.1 & 5.2 \\
    Far background only & 62 & 94.0 & 35.5 & 22.2 & 19.8 & 2.9 & 1.6 & 1.3 \\
    Halo only & 16 & 82.5 & 76.6 & 61.0 & 49.4 & 7.2 & 26.7 & 6.6 \\
    \midrule
    \multicolumn{9}{@{}l}{\color{trainedfg}\emph{Objects without the background}} \\
    Objects only & 22 & 96.1 & 87.8 & 80.0 & 77.3 & 65.8 & 67.9 & 59.1 \\
    Objects + halo (\Halo's tokens) & 38 & 95.5 & 92.2 & 86.9 & 82.9 & 85.6 & 77.6 & 74.7 \\
    \midrule
    \multicolumn{9}{@{}l}{\color{trainedfg}\emph{Halo and far-background tokens swap encoder positions}} \\
    Far background only, at the halo's positions & 62 & 74.7 & 65.5 & 34.1 & 25.3 & n/a & 11.8 & n/a \\
    Halo at far positions + unpaired far background & 62 & 72.0 & 57.0 & 19.1 & 12.9 & n/a & 4.7 & n/a \\
    \bottomrule
  \end{tabular}
\end{table*}
\begin{table}[!t]
  \centering
  \caption{\textbf{The same hiding tests on \taskC}: accuracy (\%) of the trained full-token model on the 1{,}021 questions, with the conditions of \cref{tab:leak}. \emph{Tokens}: share of the visual tokens shown (\qwen). The two models use cells of different sizes (32$\times$32\,px for \qwen, 52$\times$30\,px for \internvl), so the halo conditions are set at the same distance in pixels on both grids: with the objects and their halo hidden the nearest visible token lies 30 and 31\,px from the objects, and with the cells two away hidden as well, 63 and 66\,px.}
  \label{tab:leak_comp}
  \footnotesize
  \setlength{\tabcolsep}{3pt}
  \begin{adjustbox}{max width=\linewidth}%
  \begin{tabular}{@{}l r cc cc@{}}
    \toprule
    & & \multicolumn{2}{c}{\qwen} & \multicolumn{2}{c}{\internvl} \\
    \cmidrule(lr){3-4}\cmidrule(lr){5-6}
    Tokens the language model sees & \hd{Tokens\\(\%)} & \hd{Whole\\frame} & \hd{Hidden\\blanked} & \hd{Whole\\frame} & \hd{Hidden\\blanked} \\
    \midrule
    Full-token & 100 & 71.1 & 71.1 & 75.4 & 75.4 \\
    All background (halo + far) & 80 & 65.7 & 37.3 & 38.5 & 29.0 \\
    Far background only & 57 & 48.2 & 22.4 & 23.5 & 22.0 \\
    Halo only & 23 & 60.0 & 36.5 & 37.4 & 29.6 \\
    Objects only & 20 & 68.9 & 67.6 & 70.8 & 69.5 \\
    Objects + halo (\Halo's tokens) & 43 & 70.8 & 70.0 & 74.6 & 73.3 \\ %
    \midrule
    \multicolumn{6}{@{}l}{\color{trainedfg}\emph{Halo and far-background tokens swap encoder positions}} \\
    Far background only, at the halo's positions & 57 & 52.2 & n/a & 27.5 & n/a \\
    Halo at far positions + unpaired far background & 57 & 40.2 & n/a & 31.0 & n/a \\
    \bottomrule
  \end{tabular}%
  \end{adjustbox}
\end{table}

\paragraph{Hiding a token.}
The hiding tests (\cref{tab:leak,tab:leak_comp}) show the language model only some of the tokens while the encoder still sees the whole frame, so whatever the model can still read from the halo must have been placed there by the encoder. A hidden token stays in the sequence, but its entry in the language model's attention mask is zero, so no token attends to it and its output is never read. Positions are computed from a full mask, so the visible tokens keep the positions they have in the complete sequence, and DeepStack features added to a hidden token change nothing that is read. As a check that no route remains, replacing the hidden tokens' encoder output and DeepStack features with strong noise moved the next-token logits by less than $10^{-4}$ on three test clips, against up to 3.3 with nothing hidden. On \internvl, whose language model takes explicit one-dimensional positions, a hidden token is simply dropped while every other token keeps its position number, which has the same effect. The outcome is that the language model still identifies most violations from the halo tokens alone, and almost none once the objects are blanked before the encoder, so the halo's object information is written into the halo tokens by the encoder's attention, which lets tokens outside the objects attend to the object patches.

\ifdefined\arxivversion\else
\begin{figure*}[!t]
  \centering
  \includegraphics[width=\linewidth]{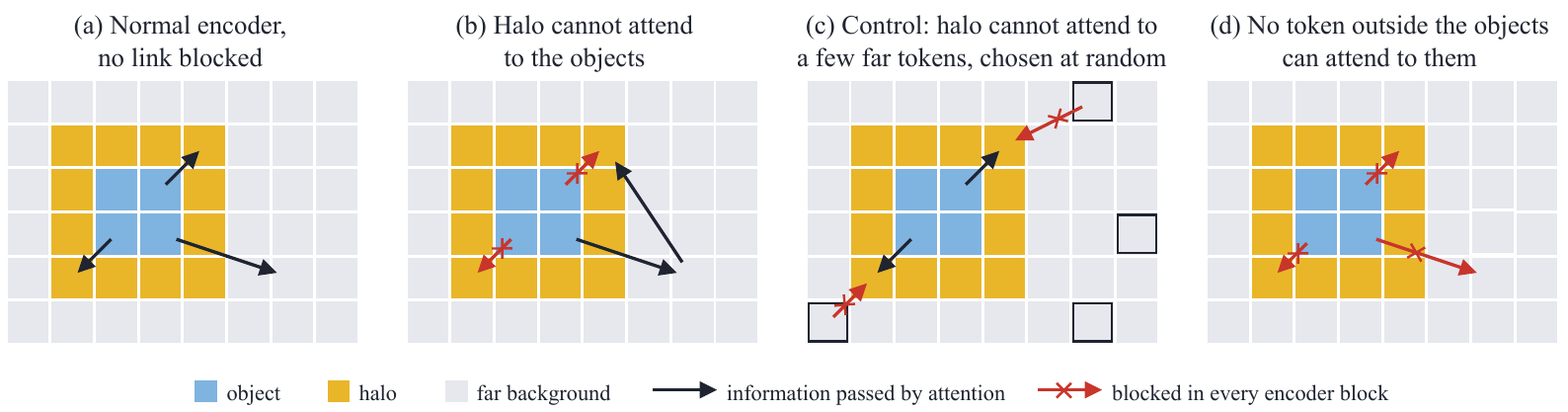}
  \caption{\textbf{The four attention-block conditions of \cref{tab:attnblock}.} Each panel shows one frame's tokens, with arrows for information passed by attention, from the attended token to the attending one, in every encoder block. (b) blocks only the direct links from the objects to their halo, and indirect routes through other tokens stay open. In (c), the blocked far tokens are chosen at random, as many per frame as there are object tokens, and the halo still attends to everything else, the objects included. (d) blocks every link from the objects.}
  \label{fig:attnblock}
\end{figure*}
\fi

\paragraph{Swapping encoder positions.}
The swap test asks whether what a background token carries about an object depends on the position signal the encoder assigns to the token, or on the token's own pixels. We change only the encoder's positions. Every cell next to an object is paired with one of the cells farthest from any object, and the pair exchanges its position signals, for \qwen the absolute position embedding and the rotary angles of its four patches and for \internvl the rows of its position table, while pixels, token order and the language model's positions stay untouched. 99.7\% of the cells next to objects find a partner on \taskP and 99.8\% on \taskC (97.9\% for \internvl), and the rest keep their positions. The first swap row of \cref{tab:leak,tab:leak_comp} shows the far tokens, the paired ones at the halo's positions, and the second the halo tokens at far positions with the unpaired far tokens. Because the swap puts patches at positions the encoder never saw them at in training, both rows also raise false alarms. The share of pairs with the plausible clip accepted and the violation identified still rises under the first swap, from 19.8 to 25.3\% on \qwen ($p<10^{-3}$) and from 1.5 to 11.2\% on \internvl ($p<10^{-20}$), so the gain is not only a bias toward calling clips implausible. Panel (c) of \cref{fig:swap} shows the halo alone, on \qwen's \taskP. At its own positions it identifies 61.0\% of the violations, at far positions 7.5\% and with its positions shuffled among its own cells, the same permutation in every frame, 26.3\%. The outcome is that far-background pixels encoded at the halo's positions start to carry object information and halo pixels moved to far positions lose it, so what a token carries is decided by where the encoder places it, not by its pixels.

\paragraph{Statistical tests.}
Every comparison in \cref{tab:leak,tab:leak_comp} is a paired exact McNemar test on the same pairs (\taskP, violation identified) or questions (\taskC), and each conclusion in this paragraph holds on both models and both benchmarks unless said otherwise. Blanking the hidden tokens before the encoder takes away what the background rows knew. On \qwen every background row drops significantly. On \internvl the all-background and halo-only rows drop significantly too ($p<10^{-6}$), while its far background carries almost nothing with or without blanking. The rows that show the objects barely drop, significantly only on \taskP. The halo carries as much as the whole background, with no difference between the two except on \qwen's \taskC, where halo only is 5.7 points lower ($p<10^{-7}$), and far more than the far background ($p<10^{-13}$). With the rest of the frame blanked, objects + halo does not differ from the full-token model on \qwen ($p\ge0.17$), is a little below it on \internvl ($p\le0.01$), and is above objects only ($p\le0.011$). Swapping encoder positions changes the result ($p\le0.005$). In short, the halo's object information is placed there by the encoder, it is specific to the halo rather than to the background at large, and it depends on the position signal the encoder assigns to the token.

\paragraph{Tracing the encoder block by block.}
The trace asks whether a halo token holds information about its own object or about every object, with no language model and no training. We blank one object, run the frozen encoder on the frame with and without it, and measure how far each token's vector moves after every block, relative to the mean token norm, averaged over the tokens of each group. Only that object's pixels differ, so a token that moves has picked up information about it. \cref{fig:trace} uses 100 \taskP scenes, 100 \taskC clips and 100 Perception Test videos, three frames each, processed as in training. Object tokens are the cells an object covers by at least 3\%, on all three benchmarks, so on Perception Test the trace uses a stricter rule than \Halo, which counts any mask pixel there (\cref{sec:supp_schemes}). The halo is one step away and the far background three or more steps from every object. \cref{fig:trace_bench} shows each benchmark on its own. At block 16 the halo tokens of the blanked object move on average 2.4 to 4.1 times as far as the halo tokens of the other objects on \qwen (2.3 to 3.9 on \internvl). Blanking every object at once keeps the ordering with a smaller margin, the halo tokens moving on average 1.33 times as far as the far-background tokens on \qwen (95\% interval 1.30 to 1.36) and 1.32 times on \internvl. A halo token therefore holds information mainly about its own object, not about every object in the frame.

\paragraph{Where the encoder looks.}
We also measure the encoder's attention itself, with no intervention. For every patch we take the share of its attention that lands on object patches, relative to the objects' share of the frame (frozen encoders, 200 test clips, every sixth frame), so a value of one means a patch attends to the objects no more than their size alone would give. On \qwen only the cells next to objects attend to them above chance, up to about twice chance in the middle layers, while from two cells on the mean is at or below chance and only a few heads per layer reach the objects. \internvl gives 1.22 times chance next to the objects and 1.03 to 1.05 further away, so it mixes the objects into distant patches at least as readily as \qwen, and the smaller amount of object information in its background is not a matter of where it looks.

\paragraph{Blocking encoder attention.}
The trace shows where an object's information ends up, not how it gets there. Direct attention from the halo to the object, a chain through other tokens or diffuse mixing would all move the halo's vectors alike. We therefore cut chosen attention links inside the frozen encoder of the trained full-token \qwen model and read the result through the language model, which in every condition sees only the halo tokens, as in the halo-only row of \cref{tab:leak} (\cref{fig:attnblock}). Pixels, positions and the language model's input never change, and with nothing cut the answers equal the halo-only row, so whatever the halo loses when a link is cut is what that link carried. Cutting the halo's attention to the object patches drops identification from 61.0\% to 9.5\% (\cref{tab:attnblock}), close to the 7.2\% of blanking the objects before the encoder, and cutting every link from the objects gives 9.2\%, while cutting as many links to random far-background tokens leaves 59.0\% ($p=0.11$). \taskC behaves the same way (60.0\% to 37.8\% and 39.2\% against 36.5\% with the objects blanked, and 61.2\% for the control). The halo receives the objects' information almost entirely by attending to them directly, which agrees with the trace from the other side.

\begin{table}[!t]
  \centering
  \caption{\textbf{Measured training and inference cost of each input} on H200 GPUs. Training: seconds per optimizer step on \taskC, effective batch 32 on two GPUs, the same recipe for every input. Inference: seconds per \taskP clip on one GPU, answer included. Inference without the cap on the predicted tokens, measured on an A6000, is in \cref{sec:supp_predicted}. These runs used a single loader thread. With four loader workers and eight threads per rank, \qwen takes 95.5\,s (full-token) and 43.5\,s (\Halo) per step.}
  \label{tab:cost}
  \footnotesize
  \setlength{\tabcolsep}{4pt}
  \begin{tabular}{@{}>{\columncolor{white}[0pt][\tabcolsep]}l c>{\columncolor{white}[\tabcolsep][0pt]}c@{}}
    \toprule
    & Qwen3-VL & InternVL \\
    \midrule
    \multicolumn{3}{@{}l}{\emph{Training, seconds per step}} \\
    Full-token & 115.3 & 54.4 \\
    \rowcolor{oursbg}\Halo & 58.9 & 28.5 \\
    Objects only & 41.1 & 14.7 \\
    Coarse view only & 28.2 & 6.9 \\
    Temporal redundancy pruning & 57.5 & 31.3 \\
    AutoGaze & 26.9 & 6.0 \\
    DivPrune & 68.1 & 33.3 \\
    \midrule
    \multicolumn{3}{@{}l}{\emph{Inference, seconds per clip}} \\
    Full-token & 2.6 & 3.2 \\
    \rowcolor{oursbg}\Halo & 2.0 & 2.6 \\
    Head that predicts the objects & 0.22 & 0.22 \\
    \bottomrule
  \end{tabular}
\end{table}
\begin{table}[!t]
  \centering
  \caption{\textbf{What the halo loses when its attention links to the objects are cut inside the encoder} (\cref{fig:attnblock}). \qwen on \taskP (first three columns) and \taskC (last column), the language model sees only the halo. A row blocks the listed tokens from attending to the second group, in every encoder block. Plaus.: plausible clips accepted. Every value is a percentage.}
  \label{tab:attnblock}
  \footnotesize
  \setlength{\tabcolsep}{3pt}
  \begin{tabular}{@{}l ccc c@{}}
    \toprule
    Attention blocked & Plaus. & Flagged & Identified & \taskCs \\
    \midrule
    None & 82.5 & 76.6 & 61.0 & 60.0 \\
    Halo to random far tokens & 77.4 & 76.6 & 59.0 & 61.2 \\ %
    Halo to objects & 61.3 & 55.1 & 9.5 & 37.8 \\ %
    All other tokens to objects & 60.0 & 57.2 & 9.2 & 39.2 \\ %
    \midrule
    Objects blanked before encoder & 67.1 & 52.3 & 7.2 & 36.5 \\
    \bottomrule
  \end{tabular}
\end{table}

\section{Measured training and inference cost}
\label{sec:supp_cost}

Removing patches before the encoder roughly halves the time per training step on both models (\cref{tab:cost}). DivPrune, which prunes after the encoder, trains slower than \Halo, and the training-free methods leave the encoder's cost untouched by construction.
Inference per clip falls by about a fifth, because generating the answer, not encoding the video, dominates it. The head that predicts the object locations runs once per clip and is shared by both models.